\documentclass[letterpaper]{article} 
\usepackage{aaai2027}  
\usepackage[hyphens]{url}  
\usepackage{graphicx} 
\usepackage{natbib}  
\usepackage{caption} 
\usepackage{algorithm}
\usepackage{algorithmic}

\usepackage{newfloat}
\usepackage{listings}
\DeclareCaptionStyle{ruled}{labelfont=normalfont,labelsep=colon,strut=off} 
\floatstyle{ruled}
\newfloat{listing}{tb}{lst}{}
\floatname{listing}{Listing}

\usepackage{booktabs}
\usepackage{amsmath}
\usepackage{amssymb}
\usepackage{cleveref}
\usepackage{multirow}

\title{Scaling Event-Based Deblurring Supervision via Event-Guided Reblurring}
\author{
    Yuhwan Jeong\equalcontrib,
    Hoonhee Cho\equalcontrib\footnote{Now at Artificial Intelligence Graduate School, Gwangju Institute of Science and Technology (GIST).},
    Kuk-Jin Yoon\corresponding
}
\affiliations{
    Visual Intelligence Lab, KAIST\\
    \{jeongyh98, gnsgnsgml, kjyoon\}@kaist.ac.kr
}

\begin{document}

\maketitle

\begin{abstract}
Event-based motion deblurring datasets, particularly those containing real motion blur, remain limited in scale and difficult to expand due to the need for dedicated, synchronized data acquisition.
Pooling existing datasets is a straightforward way to increase supervision, but source-specific event statistics and blur formation may limit the effectiveness of their blurry observations for a fixed target-domain task.
We propose ReBlurED, a target-trained event-conditioned diffusion framework that learns the target-domain conditional blur distribution from real target triplets.
Given external sharp-event pairs, ReBlurED preserves their scene and motion content while replacing the corresponding source blurry observations with target-calibrated samples.
Blur Kernel Guidance incorporates spatially varying event cues into the diffusion process.
Once trained, a single ReBlurED model can reblur pairs from multiple external datasets without source blurry observations or per-source retraining, while event-window variation produces multiple blur extents from each sharp image.
ReBlurED consistently improves performance across four deblurring backbones, demonstrating the effectiveness of target-calibrated blurry-observation replacement for reusing external sharp-event data.
\end{abstract}

\begin{links}
    \link{Project page}{https://reblured.github.io}
\end{links}

\section{Introduction}
\label{sec:intro}

Motion deblurring~\cite{pan2016blind,michaeli2014blind,chakrabarti2016neural} aims to recover sharp images from motion-degraded observations and is important for applications such as autonomous driving and robotics. While conventional cameras integrate scene changes over the exposure time, event cameras~\cite{gallego2020event} asynchronously capture brightness changes at high temporal resolution. Their spatiotemporal patterns provide useful motion cues, enabling event-based deblurring methods~\cite{pan2019bringing,jiang2020learning,zhang2022unifying,zhang2023generalizing,vitoria2023event} to complement conventional frames.

\begin{figure}[t!]
    \centering
    \includegraphics[width=.99\linewidth]{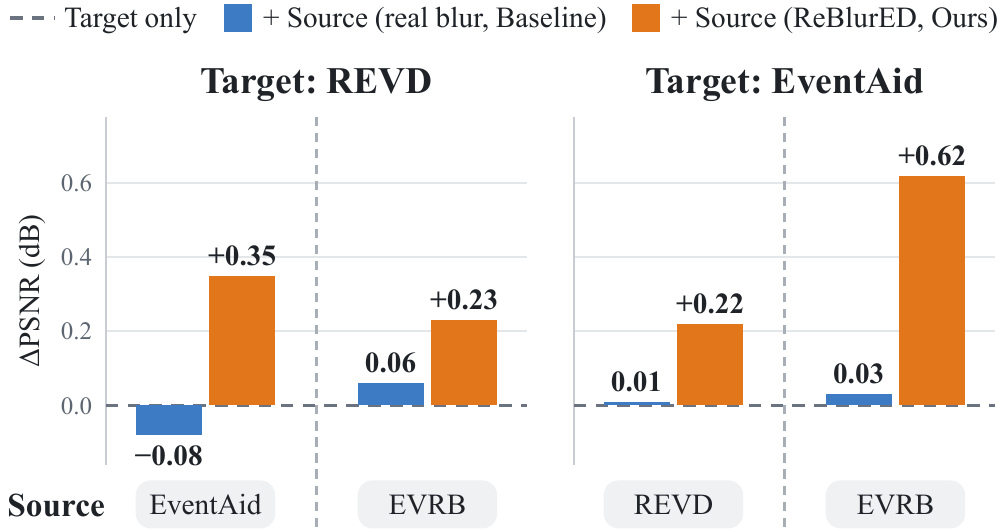}
    \caption{PSNR difference relative to target-only training when source data are added. Using source-domain real-blur observations provides limited or inconsistent benefits, whereas replacing them with ReBlurED-generated blur consistently improves target-domain deblurring.}
    \label{fig:teaser}
\end{figure}

Real-world motion deblurring datasets, particularly those containing real motion blur, remain limited in scale. Collecting such data requires dedicated capture systems and carefully controlled acquisition, making dataset expansion costly and difficult. This challenge is even more pronounced for event-based motion deblurring, where conventional frames and event streams must be jointly captured and synchronized~\cite{kim2024frequency,duan2023eventaid,sun2025evdm}. Scaling the amount and diversity of training data is therefore important for improving the performance and generalization of event-based deblurring models.

A straightforward approach is to combine existing real-world event-based deblurring datasets, each of which contributes additional scenes, motions, illumination conditions, and camera configurations. However, direct joint training may not fully exploit this additional diversity for a fixed target-domain task. As shown in Fig.~\ref{fig:teaser}, directly incorporating real-blur observations from an additional source domain yields only marginal improvements or even degrades deblurring performance, despite increasing the amount of training data. Differences in sensor properties, contrast thresholds, exposure settings, noise, and synchronization give rise to source-specific event statistics~\cite{jeong2024towards} and blur characteristics. Consequently, the source-specific blurry observations may prevent the additional scene and motion diversity from serving as effective supervision for the target domain.

We investigate how external datasets can be effectively leveraged for target-domain deblurring. External sharp images and event streams provide valuable scene and motion diversity, whereas their paired blurry observations reflect source-specific capture processes. We therefore preserve the external sharp-event pairs and replace only their blurry observations through cross-domain reblurring with a conditional blur model learned from real target-domain data. This strategy does not assume that blur formation is the only difference between datasets, since the source event distributions remain unchanged; rather, it replaces blurry observations to better complement the target supervision. Preserving the sharp-event pairs also allows the effect of blur replacement to be distinguished from the benefit of scene and motion diversity.

Existing blur-synthesis approaches provide ways to construct training observations. Physics-based methods such as RSBlur~\cite{rim2022realistic} simulate exposure integration and camera processing, while learned reblurring methods such as ID-Blau~\cite{wu2024id} generate blur using motion information estimated from RGB frames. These formulations differ in their motion cues and image-formation models. However, they are not specifically designed to learn target-domain blur characteristics from real triplets while directly conditioning the generation process on the paired event stream.

To address this problem, we propose \textbf{ReBlurED}, an event-conditioned diffusion framework for cross-domain reblurring. ReBlurED builds on diffusion models~\cite{ho2020denoising,song2021score}, which learn data distributions by reversing a gradual noising process. It is trained on real blur-sharp-event triplets from the target dataset to generate blurry observations conditioned on sharp images and events. Its Blur Kernel Guidance (BKG) module provides spatially varying feature aggregation and event-dependent residual modulation. The resulting model generates non-uniform blur that reflects the motion cues in input events while following target-domain blur characteristics.

Once trained for a target dataset, ReBlurED can process sharp-event pairs from multiple external datasets without using their blurry images or retraining the generator for each source. It can also construct multiple synthesized blur variants from the same sharp image by changing the temporal duration of its paired event stream. This event-window variation provides an empirical augmentation axis rather than calibrated control of physical blur extent. A single target-trained model can support both cross-dataset reuse and further expansion of the available sharp-event observations.

We evaluate ReBlurED in complementary in-domain and cross-domain settings. In-domain experiments hold the data domain and sharp-event content fixed to compare generated and real blurry observations as supervision. Cross-domain experiments evaluate the practical reuse of external sharp-event pairs after replacing their source blurry observations.

We further examine blur-synthesis quality and data scalability. ReBlurED generates blurry images that better match target real blur than the evaluated synthesis baselines. In in-domain experiments, these observations provide effective supervision across multiple frame-based and event-based deblurring backbones. In cross-domain experiments, cross-domain reblurred observations provide better supervision than directly pooling the corresponding real source triplets. Event-window variants yield further gains as the generated training set grows. These results validate ReBlurED-generated blur as supervision and demonstrate its utility for reusing external sharp-event observations.

Our contributions are summarized as follows.
\begin{itemize}
\item We introduce cross-domain reblurring as a strategy for more effectively reusing existing cross-dataset triplets, preserving their sharp images and event streams while replacing their source-specific blurry observations.
\item We propose ReBlurED, an event-conditioned diffusion framework with Blur Kernel Guidance that learns target-domain blur characteristics from real triplets and applies them to external sharp-event pairs.
\item We validate the generated blur through in-domain experiments and demonstrate its practical utility through cross-domain training and data-scaling experiments across multiple deblurring backbones and datasets.
\end{itemize}

\begin{figure*}[t]
    \centering
    \includegraphics[width=.9\linewidth]{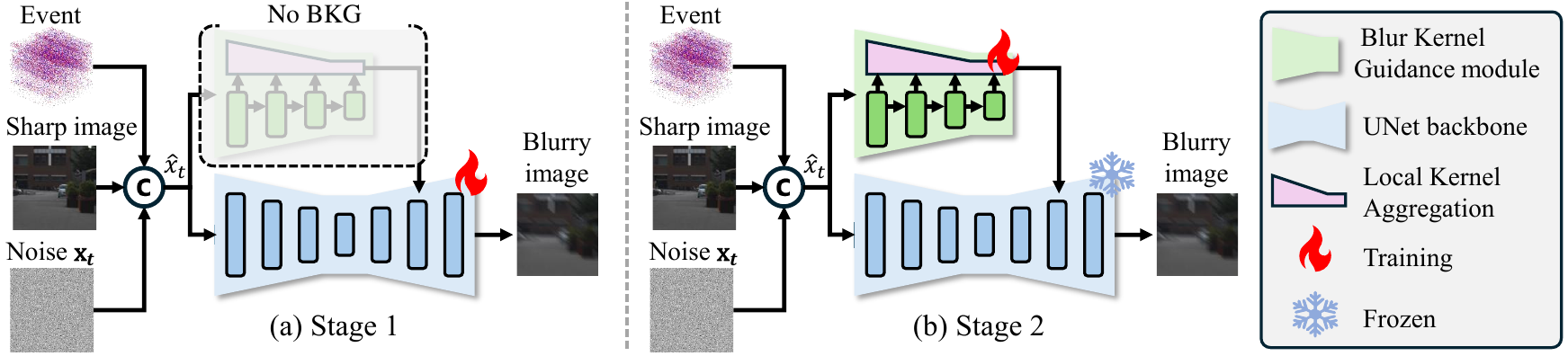}

    \caption{\textbf{Overview of ReBlurED.}
    (a) Stage 1 trains a UNet backbone on real target triplets to model the target-domain conditional blur distribution. (b) Stage 2 freezes this backbone and learns the Blur Kernel Guidance (BKG) module, which adds spatially varying feature aggregation and event-dependent residual modulation.}
    \label{fig:overall}
\end{figure*}

\section{Related Work}
\label{sec:related_works}
\noindent
\textbf{RGB-only motion deblurring.}
Classical motion deblurring is formulated as blind deconvolution, where a blurred image is modeled as the convolution of a latent sharp image with an unknown blur kernel. Traditional approaches exploit natural image statistics or patch priors to estimate spatially invariant or non-uniform kernels and recover sharp images~\cite{fergus2006removing,shan2008high,levin2009understanding,michaeli2014blind,pan2016blind,bahat2017non}. Their parametric blur models can be restrictive under complex object motion, strong camera shake, and real-world noise. CNN-based methods~\cite{chakrabarti2016neural,nah2017deep,tao2018scale,wieschollek2017learning,kupyn2018deblurgan,kupyn2019deblurgan} and transformer-based methods~\cite{zamir2022restormer,tsai2022stripformer} have substantially improved deblurring quality in dynamic scenes. Diffusion-based restoration methods~\cite{kawar2021snips,kawar2022denoising,chung2023diffusion} further use pretrained diffusion models as clean-image priors for deblurring and other restoration tasks.

\noindent
\textbf{Event-based motion deblurring.}
Multi-modal motion deblurring leverages auxiliary signals such as depth~\cite{hu2014joint}, polarization~\cite{chen2025polarization}, stereo~\cite{zhou2019davanet}, or events~\cite{pan2019bringing,pan2020high} to complement conventional frames. Among these modalities, event cameras provide high-temporal-resolution measurements that capture brightness changes during frame exposure~\cite{gallego2020event}. Early event-based deblurring methods establish a physical relationship between event streams and motion blur to recover latent sharp images~\cite{pan2019bringing}. Subsequent learning-based approaches jointly process blurry frames and events to learn motion-aware restoration~\cite{haoyu2020learning,jiang2020learning,lin2020learning,wang2020event,xu2021motion,shang2021bringing,zhang2021fine,zhang2022unifying,vitoria2023event,zhang2023generalizing,yang2023event}. Recent methods further improve cross-modal interaction through modality-aware~\cite{sun2022event,xu2025motion} and frequency-aware designs~\cite{kim2024frequency}.

Most learning-based methods rely on temporally aligned blur-sharp-event triplets. Real-captured datasets such as UEVD~\cite{kim2022event} and EventAid~\cite{duan2023eventaid} provide such supervision, but acquiring aligned triplets requires specialized capture systems, limiting the available scene and motion diversity. Existing studies mainly develop restoration architectures for the available triplets, while reusing external sharp-event pairs for target-domain training remains underexplored. ReBlurED addresses this by reblurring them with the target-domain blur distribution.

\noindent
\textbf{Blur synthesis for augmentation.}
Real-world deblurring benchmarks have highlighted the importance of realistic acquisition effects~\cite{rim2020real,rim2022realistic}. Blur synthesis provides additional training observations. RSBlur~\cite{rim2022realistic} uses a prescribed pipeline that models exposure integration and can include saturation, sensor noise, RAW processing, and ISP effects given camera parameters. ID-Blau~\cite{wu2024id} instead learns diffusion-based reblurring conditioned on optical flow from RGB frames. Event-to-video methods can reconstruct intermediate frames from events before temporal integration~\cite{pan2020high,rebecq2019events}, so the synthesized blur depends on the reconstruction.
These baselines differ in motion cues and image formation, but none combines target-domain blur learning from real triplets with direct event conditioning. Event-guided blur synthesis has also been explored for unpaired~\cite{cho2026event} and domain-adaptive deblurring~\cite{jung2026evbs}, whereas ReBlurED replaces only the blurry observations of external sharp-event pairs.

\section{Proposed Method}
\label{sec:method}

\subsection{Method Overview}
\Cref{fig:overall} presents ReBlurED, which models a target-domain conditional blur distribution $p_{\theta}^{tgt}(B\mid S,E)$ from real target blur-sharp-event triplets.
During training, the unnoised real blurry image is the diffusion target $\mathbf{x}_0$, while its paired sharp image $c_{\text{sharp}}$ and event representation $c_{\text{event}}$ provide the conditioning inputs.
Given a noisy sample $\mathbf{x}_t$, the model predicts the added diffusion noise and synthesizes a target-domain blurry observation through reverse diffusion.
The UNet backbone receives the channel-wise concatenation $\hat{x}_t =[\mathbf{x}_t, c_{\text{sharp}}, c_{\text{event}}]$ in Stage 1.

Simple concatenation establishes an event-conditioned distribution but leaves all interactions among noisy-image, sharp-content, and event features to the backbone.
We therefore use a two-stage training strategy.
Stage 1 learns conditional reblurring from target-domain data.
Stage 2 freezes the pretrained UNet parameters and introduces BKG as a parallel guidance branch.
BKG predicts spatially varying feature-aggregation kernels from the combined features and modulates the resulting residuals with event-only features.
The first operation supports locally varying aggregation, while the second adapts the strength of the injected guidance according to event activity.
Together, they provide blur-oriented architectural biases without assigning a physical interpretation to the learned kernels or modulation weights.

\subsection{Stage 1 Event-Conditioned Reblurring}
\label{sec:event}

Real motion blur is spatially non-uniform due to projected motion, depth changes, occlusion, exposure integration, and sensor processing.
Because a paired sharp image and event stream do not fully specify all these factors, the same conditioning pair may be consistent with multiple blurry observations.
Prescribed formation pipelines approximate this process but often require unavailable camera parameters and modeling choices.
Conditional diffusion instead learns the distribution of real target blurry observations conditioned on paired sharp images and events.

Let $p_{\mathrm{data}}^{tgt}(B,S,E)$ denote the target real-triplet distribution.
The conditional noise-prediction objective trains the reverse process to approximate $p_{\mathrm{data}}^{tgt}(B\mid S,E)$ with $p_{\theta}^{tgt}(B\mid S,E)$.
Because all unnoised diffusion targets are real target blurry observations, the generated blur is anchored to target rather than source statistics.

\begin{figure*}[t]
    \centering
    \includegraphics[width=.9\linewidth]{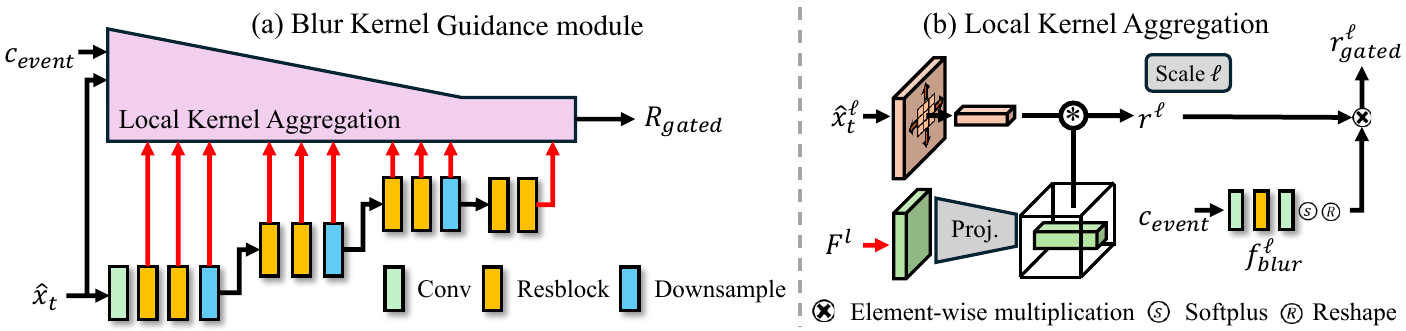}

    \caption{\textbf{Blur Kernel Guidance module.}
    At each scale $\ell$, the BKG encoder extracts $F^{\ell}$ and predicts kernels that aggregate local patches from the resolution-matched conditioning feature. An event-only gating weight then modulates the resulting residual $r^{\ell}$ before it is injected into the frozen diffusion UNet.}
    \label{fig:bkg}
\end{figure*}

The paired event stream provides sample-specific motion information for this mapping.
As an asynchronous, high-rate stream of per-pixel brightness changes, $c_{\text{event}}$ records spatiotemporal image changes throughout the exposure interval.
It does not directly specify an optical-flow field or an exact motion trajectory, but its polarity and spatiotemporal activity are relevant to blur dynamics in motion-dominated sequences.
We therefore use $c_{\text{event}}$ as a direct conditioning signal rather than converting it into an explicit trajectory.

A diffusion UNet $\epsilon_{\theta}$ is trained from scratch to predict the Gaussian noise added to the blurry target during the forward diffusion process.
The model is conditioned on $\hat{x}_t = [\mathbf{x}_t, c_{\text{sharp}}, c_{\text{event}}]$ by concatenating all inputs along the channel dimension.
The training objective follows the standard noise-prediction loss of conditional diffusion.
\begin{equation}
\mathcal{L}(\theta)=\mathbb{E}_{\mathbf{x}_0,\,\hat{x}_t,\,t,\,\epsilon}\Big[\;\|\epsilon - \epsilon_{\theta}(t, \hat{x}_t)\|_2^2\;\Big], \; \epsilon\sim\mathcal{N}(0,\mathbf{I}).
\label{eq:cond-ddpm-loss}
\end{equation}
Stage 2 makes the implicit interaction among content and event features in this concatenation more structured and evaluates its contribution through downstream ablation.

\subsection{Stage 2 Blur Kernel Guidance}
\label{sec:bkg}

In Stage 2, motivated by ControlNet~\cite{zhang2023adding}, we freeze the pretrained parameters of the Stage 1 UNet and introduce BKG as a parallel guidance branch that receives the same combined input $\hat{x}_t$.
BKG implements two complementary operations motivated by non-uniform motion blur.
\textbf{Local Kernel Aggregation (LKA)} predicts spatially varying kernels from features that jointly encode the noisy image, sharp image, and event representation, then uses those kernels to aggregate local conditioning patches.
This locally adaptive operation gives the guidance branch a direct mechanism for representing blur patterns that vary across spatial location.
Unlike kernel-guided convolution for deblurring~\cite{kaufman2020deblurring}, LKA aggregates event-conditioned features for blur synthesis.
\textbf{Event-conditioned Blur Gating (EBG)} predicts a modulation weight from event-only features and applies it to the LKA residual.
It lets local aggregation vary with the observed event activity.
The two components form a structural decomposition of network operations, not a physical decomposition into motion direction and magnitude.

A UNet-like BKG encoder takes $\hat{x}_t$ as input and produces multi-scale features $\{F^{\ell}\}_{\ell=1}^{L}$, where the last scale $\ell=L$ corresponds to the bottleneck block.
For each scale $\ell$, a kernel head predicts spatially varying kernels $K^{\ell} = f_{\text{kernel}}^{\ell}(F^{\ell})$.
In parallel, as shown by the \textit{Proj.} block in Fig.~\ref{fig:bkg}~(b), $\hat{x}_t$ is downsampled to the corresponding spatial scale and passed through a projection layer.
\begin{equation}
\tilde{x}_t^{\ell} = g^{\ell}\bigl(\mathrm{Downsample}_{\ell}(\hat{x}_t)\bigr), \qquad P^{\ell} = \mathrm{Unfold}(\tilde{x}_t^{\ell}).
\end{equation}
LKA then produces the residual $r^{\ell} = K^{\ell} \circledast P^{\ell}$.
For EBG, an event-only encoder $f_{\text{blur}}$ predicts a non-negative base weight $\mathbf{w}_{\text{gate}} = \mathrm{Softplus}(f_{\text{blur}}(c_{\text{event}}))$.
This weight is resized to each scale as $\mathbf{w}_{\text{gate}}^{\ell}$ and modulates the corresponding LKA residual through a learnable $\alpha_{\ell}$.
\begin{equation}
r_{\text{gated}}^{\ell} = r^{\ell} \odot \bigl(1 + \alpha_{\ell}\mathbf{w}_{\text{gate}}^{\ell}\bigr),
\label{eq:blur-gated-residual}
\end{equation}
where $\odot$ denotes element-wise multiplication with channel-wise broadcasting.

\begin{figure*}[t]
    \centering
    \includegraphics[width=.85\linewidth]{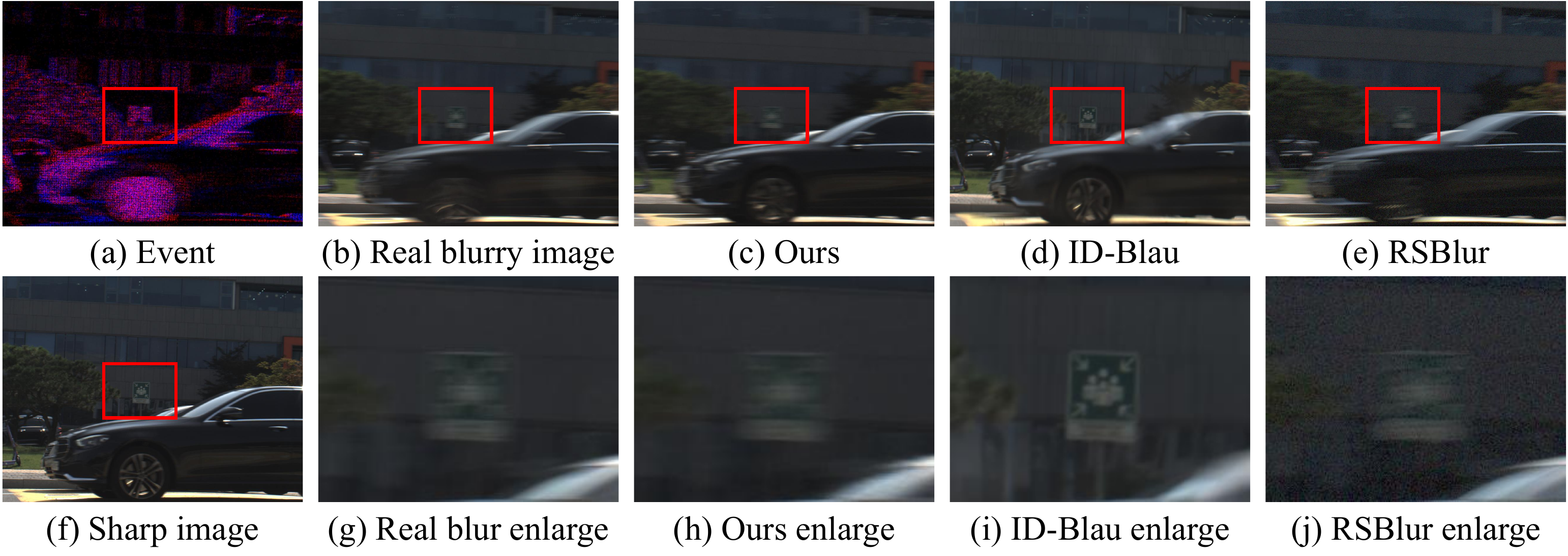}

    \caption{\textbf{Qualitative comparison of blur synthesis results} on REVD. (a) Input events and (b) corresponding real blurry images. Blur synthesized by (c) ReBlurED (Ours), (d) ID-Blau, and (e) RSBlur. (f) Input sharp image. (g-j) Zoomed-in views of the red boxes in (b-e). Additional EventAid results are provided in the supplementary material.}
    \label{fig:qual_blur}
\end{figure*}

The gated residuals $\{r_{\text{gated}}^{\ell}\}_{\ell=1}^{L}$ are injected into the corresponding encoder and bottleneck blocks of the frozen diffusion UNet, with the last scale $\ell=L$ applied to the bottleneck.
The learned kernels and gating weights are latent network features rather than estimates of a physical blur kernel, motion direction, or motion magnitude.
At inference, we vary the temporal duration of the event stream paired with the same sharp image, using relative window lengths of $\times0.25$, $\times1.0$, and $\times2.0$ in the supplementary analysis.
Changing this duration modifies the conditioning input and produces empirical variation in the synthesized blur.
This provides a practical augmentation axis for producing multiple synthesized blur variants without implying calibrated control of physical blur extent.
Once trained, the same generator can also be applied to external sharp-event pairs without using their source blurry images, retraining for each source dataset, or optimizing a generator for each sample.
This amortized use lets the number of constructed training pairs scale with the available sharp-event pool.
The resulting triplets preserve the source sharp-event distribution $p_{\mathrm{data}}^{src}(S,E)$ and replace only $p_{\mathrm{data}}^{src}(B\mid S,E)$ with $p_{\theta}^{tgt}(B\mid S,E)$, so source appearance and event-distribution shifts remain present.

The Stage 2 objective optimizes only the BKG parameters $\phi$, with the UNet backbone parameters $\theta$ frozen.
Let $R_{\text{gated}} = \{r_{\text{gated}}^{\ell}\}_{\ell=1}^{L}$ denote the gated residuals produced by BKG.
The training objective is the standard diffusion loss,
\begin{equation}
\mathcal{L}_{\text{BKG}}(\phi)= \mathbb{E}_{\mathbf{x}_0,\,\hat{x}_t,\,t,\,\epsilon}\Big[\, \|\epsilon - \epsilon_{\theta}\!\left(t,\, \hat{x}_t,\, R_{\text{gated}}\right)\|_2^2 \,\Big].
\label{eq:stage2-loss}
\end{equation}

\section{Experiments}
\label{sec:experiments}

\subsection{Experimental Setup}
\label{sec:experimental_setup}
We evaluate the deblurring gains from synthetic data augmentation in in-domain and cross-domain settings, which share a common training pipeline.
Here, $\mathcal{D}^{src}$ denotes the auxiliary data pool, a disjoint subset of the target dataset in the in-domain setting and a separate dataset in the cross-domain setting.
A synthesis model $G$ is trained on real blur-sharp-event triplets from the target dataset $\mathcal{D}^{tgt}$ and reblurs sharp images and events from $\mathcal{D}^{src}$ to construct $\tilde{\mathcal{D}}^{src}$, pairing each synthesized blurry observation with the original sharp target and event stream.
Each deblurring model is trained on $\mathcal{D}^{tgt} \cup \tilde{\mathcal{D}}^{src}$ and evaluated on the target test split.

We evaluate downstream performance using three event-based deblurring methods, REDNet~\cite{xu2021motion}, EFNet~\cite{sun2022event}, and MAT~\cite{xu2025motion}, along with the RGB-only X-Restormer~\cite{chen2024comparative}.
For blur synthesis comparisons, we use ID-Blau~\cite{wu2024id}, which relies on optical flow estimated by RAFT~\cite{teed2020raft}, and RSBlur~\cite{rim2022realistic}, which follows a prescribed image-formation process.
Because the evaluated datasets lack camera configurations required by some RSBlur components, including sensor parameters, we omit the unavailable components.
The reported RSBlur results therefore reflect our implemented configuration.
All deblurring models are trained for 200,000 steps.
We report PSNR and SSIM on the held-out target test split of $\mathcal{D}^{tgt}$.

\begin{table}[t]
\centering
\small
\begin{tabular}{l|cccc}
\hline
Metric & Sharp & RSBlur & ID-Blau & \textbf{Ours} \\
\hline
FID ($\downarrow$) & 53.82 & 29.84 & 16.44 & \textbf{16.04} \\
KID ($\downarrow$) & 22.44 & 10.78 & 4.54 & \textbf{2.51} \\
LPIPS ($\downarrow$) & 0.1936 & 0.0906 & 0.1074 & \textbf{0.0850} \\
\hline
\end{tabular}
\caption{Blur synthesis quality on REVD. Lower is better.}
\label{tab:blur_fid}
\end{table}

\subsection{Implementation Details}
\label{sec:implementation_detail}

We train ReBlurED on a single NVIDIA A6000 GPU using $128 \times 128$ crops. The two-stage strategy uses an AdamW optimizer with a learning rate of $1 \times 10^{-4}$, 5,000 warmup steps, and EMA for both stages. In Stage 1, the UNet backbone is trained from scratch for 300,000 steps with a batch size of 64. In Stage 2, the backbone is frozen and the BKG module is trained for 100,000 steps with a batch size of 8. We use the voxel grid as the event representation with bin size 10. 

\subsection{Blur Synthesis Quality}
\label{sec:exp_quality}

We first evaluate the synthesis model $G$ before measuring its impact on downstream deblurring.
For this evaluation, we adopt the in-domain setup.
On each of REVD~\cite{kim2024frequency} and EventAid~\cite{duan2023eventaid}, we partition the training split into two disjoint subsets, $\mathcal{D}^{tgt}$ and $\mathcal{D}^{src}$.
$G$ is trained on $\mathcal{D}^{tgt}$ and applied to the sharp-event inputs of $\mathcal{D}^{src}$ to produce $\tilde{\mathcal{D}}^{src}$.
We compare the synthesized blurry images with the real blurry observations withheld from $\mathcal{D}^{src}$.

\begin{table}[t]
\centering
\small
\begin{tabular}{c|ccc|cc}
\hline
& Event & LKA & EBG & PSNR & SSIM \\
\hline
(a) & & & & 28.58 & 0.8781 \\
(b) & \checkmark & & & 30.95 & 0.9133 \\
(c) & \checkmark & \checkmark & & 31.04 & 0.9137 \\
(d) & \checkmark & \checkmark & \checkmark & \textbf{31.17} & \textbf{0.9151} \\
\hline
\end{tabular}
\caption{Ablation study of ReBlurED based on downstream deblurring. EFNet is trained on synthesized blur data by each variant and evaluated on the target-domain test set.}
\label{tab:ablation}
\end{table}

\begin{table*}[t!]
\centering

{
\small
\setlength{\tabcolsep}{1mm}
\renewcommand{\arraystretch}{1.12}

\begin{tabular}{c|c|c|cc|cc|cc|cc|cc}
\hline
\multirow{2}{*}{Modality}
& \multirow{2}{*}{\begin{tabular}[c]{@{}c@{}}Training\\data\end{tabular}}
& \multirow{2}{*}{Method}
& \multicolumn{4}{c|}{REVD}
& \multicolumn{4}{c|}{EventAid}
& \multicolumn{2}{c}{Average gain} \\
\cline{4-13}
& &
& PSNR & $\Delta$PSNR & SSIM & $\Delta$SSIM
& PSNR & $\Delta$PSNR & SSIM & $\Delta$SSIM
& $\Delta$PSNR & $\Delta$SSIM \\
\hline

\multirow[c]{5}{*}{\rotatebox[origin=c]{90}{\strut RGB only}}
& Target only
& \textbf{X-Restormer}
& 29.10 & -- & 0.8927 & --
& 31.91 & -- & 0.9146 & --
& -- & -- \\
\cline{2-13}

& \multirow[c]{3}{*}{\begin{tabular}[c]{@{}c@{}}+ Synthetic\\data\end{tabular}}
& w/ RSBlur
& 29.46 & +0.36
& \underline{0.8983} & \underline{+0.0056}
& \underline{33.28} & \underline{+1.37}
& \underline{0.9184} & \underline{+0.0038}
& +0.865 & \textbf{+0.0047} \\

&
& w/ ID-Blau
& 29.42 & +0.32
& 0.8966 & +0.0039
& 31.46 & -0.45
& 0.9181 & +0.0035
& -0.065 & +0.0037 \\

&
& w/ \textbf{ReBlurED}
& \underline{29.55} & \underline{+0.45}
& 0.8976 & +0.0049
& \textbf{33.54} & \textbf{+1.63}
& \textbf{0.9187} & \textbf{+0.0041}
& \textbf{+1.040} & \underline{+0.0045} \\
\cline{2-13}

& + Real data
& \emph{full training set}
& \textbf{29.61} & \textbf{+0.51}
& \textbf{0.8989} & \textbf{+0.0062}
& 33.18 & +1.27
& 0.9138 & -0.0008
& \underline{+0.890} & +0.0027 \\
\hline

\multirow[c]{15}{*}{\rotatebox[origin=c]{90}{\strut RGB-Event}}
& Target only
& \textbf{REDNet}
& 29.89 & -- & 0.8893 & --
& 28.91 & -- & 0.9066 & --
& -- & -- \\
\cline{2-13}

& \multirow[c]{3}{*}{\begin{tabular}[c]{@{}c@{}}+ Synthetic\\data\end{tabular}}
& w/ RSBlur
& 30.17 & +0.28
& 0.8923 & +0.0030
& 29.49 & +0.58
& 0.9106 & +0.0040
& +0.430 & +0.0035 \\

&
& w/ ID-Blau
& 29.84 & -0.05
& 0.8889 & -0.0004
& 30.73 & +1.82
& 0.9146 & +0.0080
& +0.885 & +0.0038 \\

&
& w/ \textbf{ReBlurED}
& \underline{30.27} & \underline{+0.38}
& \underline{0.8966} & \underline{+0.0073}
& \underline{31.52} & \underline{+2.61}
& \underline{0.9152} & \underline{+0.0086}
& \underline{+1.495} & \underline{+0.0080} \\
\cline{2-13}

& + Real data
& \emph{full training set}
& \textbf{31.90} & \textbf{+2.01}
& \textbf{0.9207} & \textbf{+0.0314}
& \textbf{31.96} & \textbf{+3.05}
& \textbf{0.9199} & \textbf{+0.0133}
& \textbf{+2.530} & \textbf{+0.0224} \\
\cline{2-13}

& Target only
& \textbf{EFNet}
& 30.45 & -- & 0.9054 & --
& 30.94 & -- & 0.9118 & --
& -- & -- \\
\cline{2-13}

& \multirow[c]{3}{*}{\begin{tabular}[c]{@{}c@{}}+ Synthetic\\data\end{tabular}}
& w/ RSBlur
& 30.95 & +0.50
& 0.9116 & +0.0062
& 32.12 & +1.18
& 0.9210 & +0.0092
& +0.840 & +0.0077 \\

&
& w/ ID-Blau
& 30.84 & +0.39
& 0.9098 & +0.0044
& 31.25 & +0.31
& \underline{0.9223} & \underline{+0.0105}
& +0.350 & +0.0075 \\

&
& w/ \textbf{ReBlurED}
& \textbf{31.17} & \textbf{+0.72}
& \textbf{0.9151} & \textbf{+0.0097}
& \underline{32.89} & \underline{+1.95}
& 0.9210 & +0.0092
& \underline{+1.335} & \underline{+0.0095} \\
\cline{2-13}

& + Real data
& \emph{full training set}
& \textbf{31.17} & \textbf{+0.72}
& \underline{0.9143} & \underline{+0.0089}
& \textbf{32.99} & \textbf{+2.05}
& \textbf{0.9259} & \textbf{+0.0141}
& \textbf{+1.385} & \textbf{+0.0115} \\
\cline{2-13}

& Target only
& \textbf{MAT}
& 30.68 & -- & 0.9062 & --
& 32.79 & -- & 0.9188 & --
& -- & -- \\
\cline{2-13}

& \multirow[c]{3}{*}{\begin{tabular}[c]{@{}c@{}}+ Synthetic\\data\end{tabular}}
& w/ RSBlur
& 31.67 & +0.99
& 0.9176 & +0.0114
& 33.40 & +0.61
& 0.9198 & +0.0010
& +0.800 & +0.0062 \\

&
& w/ ID-Blau
& 31.28 & +0.60
& 0.9132 & +0.0070
& 32.07 & -0.72
& 0.9144 & -0.0044
& -0.060 & +0.0013 \\

&
& w/ \textbf{ReBlurED}
& \underline{31.72} & \underline{+1.04}
& \underline{0.9185} & \underline{+0.0123}
& \textbf{34.13} & \textbf{+1.34}
& \underline{0.9204} & \underline{+0.0016}
& \underline{+1.190} & \underline{+0.0070} \\
\cline{2-13}

& + Real data
& \emph{full training set}
& \textbf{32.12} & \textbf{+1.44}
& \textbf{0.9227} & \textbf{+0.0165}
& \underline{33.74} & +0.95
& \textbf{0.9274} & \textbf{+0.0086}
& \textbf{+1.195} & \textbf{+0.0126} \\
\hline
\end{tabular}
}

\caption{In-domain deblurring with synthetic data augmentation. \emph{Target only} trains on $\mathcal{D}^{tgt}$ alone. \emph{+ Synthetic data} combines $\mathcal{D}^{tgt}$ with $\tilde{\mathcal{D}}^{src}$, constructed by preserving the sharp images and event streams of $\mathcal{D}^{src}$ while replacing their withheld blurry observations with those synthesized by each method. \emph{+ Real data} combines $\mathcal{D}^{tgt}$ with the original real data from $\mathcal{D}^{src}$ to form the full real-data training set. The best and second-best results in each column are marked in \textbf{bold} and \underline{underlined}, respectively.}
\label{tab:main_result}
\end{table*}

\noindent\textbf{Qualitative comparison.}
Figure~\ref{fig:qual_blur} compares synthesized blurry images on REVD, with EventAid results in the supplementary material.
ID-Blau~\cite{wu2024id} retains sharp regions or produces uneven streaks on low-texture, planar, and animated content, where RGB-derived flow is hard to estimate.
The evaluated RSBlur~\cite{rim2022realistic} implementation shows discrete or fragmented patterns with large inter-frame displacement.
ReBlurED produces spatially varying blur in event-active regions and preserves the elongated occluded-motion pattern in the last row.
This localization and variation are consistent with direct event conditioning but do not establish recovery of the exact motion trajectory.

\noindent\textbf{Quantitative comparison.}
Table~\ref{tab:blur_fid} reports FID, KID, and LPIPS against the withheld real blurry images on REVD.
ReBlurED obtains the lowest score on all three metrics under this protocol.
Its FID of $16.04$, KID of $2.51\times10^{-3}$, and LPIPS of $0.0850$ indicate closer distributional and perceptual agreement with target real blurry observations than the evaluated RSBlur and ID-Blau outputs.
These results empirically support the target-domain conditional distribution learned from target triplets, while the metrics do not by themselves establish physical equivalence to real blur.

\noindent\textbf{Ablation study.}
We evaluate the downstream contributions of event conditioning and the two BKG components, LKA and EBG. For each variant in Table~\ref{tab:ablation}, we retrain the synthesis model, generate $\tilde{\mathcal{D}}^{src}$, and train EFNet on the resulting data. Adding the paired event stream improves PSNR by $2.37$ dB, from $28.58$ to $30.95$ dB, demonstrating the downstream benefit of sample-specific event information. LKA provides a further gain of $0.09$ dB, while EBG adds another $0.13$ dB to reach $31.17$ dB. LKA enables spatially adaptive local aggregation, whereas EBG modulates the resulting residuals using event-only features. These gains support their complementary roles in event-conditioned guidance without implying that the learned kernels or weights represent physical motion direction or magnitude. More blur synthesis samples and additional results are provided in the supplementary material.

\subsection{In-Domain Reblurring}
\label{sec:exp_replacement}

To assess how faithfully ReBlurED reproduces real blur as supervision for deblurring, we conduct a controlled in-domain comparison in which the source and target real-blur distributions are matched. Here, ReBlurED-generated blur is compared with real-blur supervision as a reference.
As in the blur-synthesis quality evaluation, $\mathcal{D}^{tgt}$ and $\mathcal{D}^{src}$ are disjoint subsets of the same dataset, and $\tilde{\mathcal{D}}^{src}$ replaces the withheld blurry observations in $\mathcal{D}^{src}$ with those synthesized by each method while retaining the paired sharp images and events. We also report a full-real reference trained on $\mathcal{D}^{tgt} \cup \mathcal{D}^{src}$.

\begin{table}[t]
\centering
\small
\begin{tabular}{l|cc}
\hline
Blur for $\tilde{\mathcal{D}}^{src}$ & $\times2$ & $\times3$ \\
\hline
RSBlur & 30.95 & 30.78 \\
ID-Blau & 30.84 & 30.91 \\
\textbf{Ours} & \underline{31.17} & \textbf{31.32} \\
\hline
Real blur & \underline{31.17} & -- \\
\hline
\end{tabular}
\caption{Data-scaling results of EFNet on REVD in PSNR. $\times n$ denotes the training-set size relative to $\mathcal{D}^{tgt}$.}
\label{tab:scale}
\end{table}

\begin{table*}[t!]
\centering

{
\small
\setlength{\tabcolsep}{1.8mm}
\renewcommand{\arraystretch}{1.12}

\begin{tabular}{c|c|c|cc||c|c|c|cc}
\hline
\multicolumn{5}{c||}{Target $\mathcal{D}^{tgt}$ = REVD}
& \multicolumn{5}{c}{Target $\mathcal{D}^{tgt}$ = EventAid} \\
\hline
Source $\mathcal{D}^{src}$ & Training data & Method & PSNR & SSIM
& Source $\mathcal{D}^{src}$ & Training data & Method & PSNR & SSIM \\
\hline

-- & Target only & -- & 31.17 & 0.9143
&
-- & Target only & -- & 32.99 & 0.9259 \\
\hline

\multirow[c]{4}{*}{EventAid}
& \multirow[c]{3}{*}{\begin{tabular}[c]{@{}c@{}}+ Synthetic\\source\end{tabular}}
& w/ RSBlur
& 31.40 & 0.9143
&
\multirow[c]{4}{*}{REVD}
& \multirow[c]{3}{*}{\begin{tabular}[c]{@{}c@{}}+ Synthetic\\source\end{tabular}}
& w/ RSBlur
& 32.22 & 0.9258 \\

&
& w/ ID-Blau
& 31.07 & 0.9106
&
&
& w/ ID-Blau
& 32.35 & 0.9218 \\

&
& w/ ReBlurED
& \textbf{31.52} & \textbf{0.9169}
&
&
& w/ ReBlurED
& \textbf{33.21} & \textbf{0.9269} \\
\cline{2-5}\cline{7-10}

& + Real source
& w/ Original blur
& 31.09 & 0.9104
&
& + Real source
& w/ Original blur
& 33.00 & 0.9259 \\
\hline

\multirow[c]{4}{*}{EVRB}
& \multirow[c]{3}{*}{\begin{tabular}[c]{@{}c@{}}+ Synthetic\\source\end{tabular}}
& w/ RSBlur
& 31.19 & 0.9120
&
\multirow[c]{4}{*}{EVRB}
& \multirow[c]{3}{*}{\begin{tabular}[c]{@{}c@{}}+ Synthetic\\source\end{tabular}}
& w/ RSBlur
& 32.50 & 0.9224 \\

&
& w/ ID-Blau
& 31.14 & 0.9120
&
&
& w/ ID-Blau
& 32.41 & 0.9221 \\

&
& w/ ReBlurED
& \textbf{31.40} & \textbf{0.9145}
&
&
& w/ ReBlurED
& \textbf{33.61} & \textbf{0.9270} \\
\cline{2-5}\cline{7-10}

& + Real source
& w/ Original blur
& 31.23 & 0.9116
&
& + Real source
& w/ Original blur
& 33.02 & 0.9244 \\
\hline
\end{tabular}
}

\caption{Cross-domain training results of EFNet evaluated on the target-domain test set. \emph{Target only} uses only $\mathcal{D}^{tgt}$ for training. \emph{+ Synthetic source} combines $\mathcal{D}^{tgt}$ with $\tilde{\mathcal{D}}^{src}$, constructed by preserving the external sharp-event pairs and replacing their original blurry observations with those synthesized by each method. \emph{+ Real source} combines $\mathcal{D}^{tgt}$ with $\mathcal{D}^{src}$, using the original blurry observations paired with the same sharp images and event streams. 
}
\label{tab:cross_domain}
\end{table*}

\begin{figure}[t]
    \centering
    \includegraphics[width=.99\linewidth]{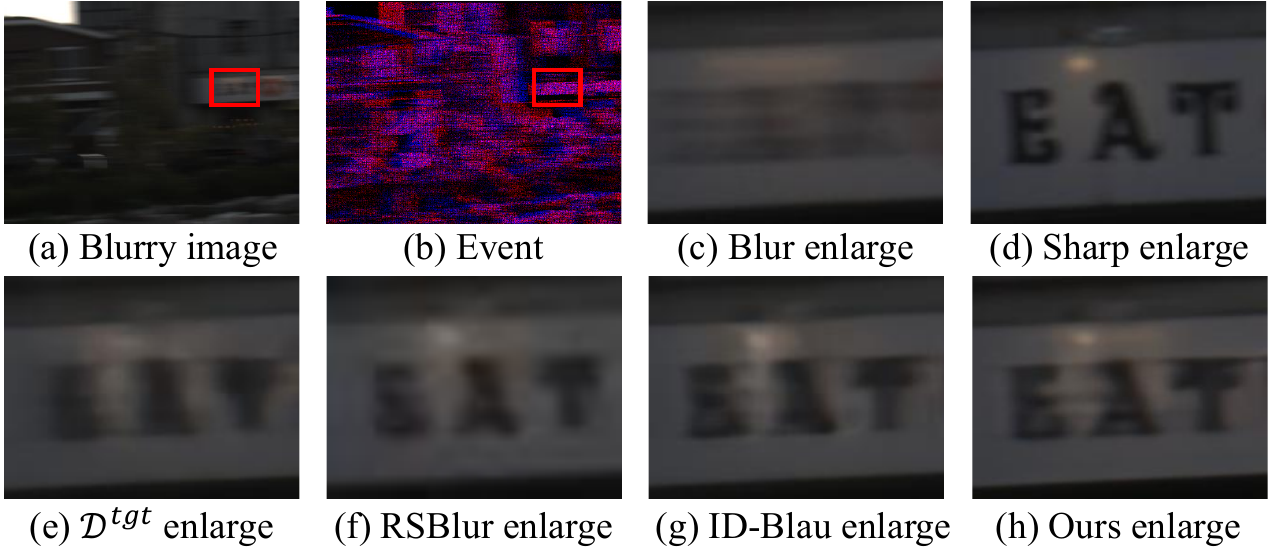}

    \caption{\textbf{Qualitative comparison of deblurring performance on the REVD dataset.} (a) Input blurry frame and (b) Corresponding event stream. (c) Zoomed-in view of the red box in (a). (d) Ground-truth sharp frame. (e-h) Deblurred results trained with (e) only $\mathcal{D}^{tgt}$, or additionally with synthetic blur from (f) RSBlur, (g) ID-Blau, and (h) Ours.}

    \label{fig:qual_deblur}
\end{figure}

Table~\ref{tab:main_result} reports results for four deblurring backbones on REVD and EventAid. ReBlurED improves both PSNR and SSIM over target-only training in all eight backbone-dataset combinations. It achieves the largest average PSNR gain among the three synthesis approaches for every backbone, with gains of $1.040$, $1.495$, $1.335$, and $1.190$ dB for X-Restormer, REDNet, EFNet, and MAT, respectively. Unlike ID-Blau, which falls below target-only training in some cases, the evaluated RSBlur implementation and ReBlurED produce positive PSNR gains in all eight combinations. The full-real reference remains stronger in most cases, supporting the utility of synthesized observations as complements rather than general replacements for real data. Nevertheless, ReBlurED meets or exceeds the full-real reference on selected metrics, including EventAid PSNR with X-Restormer and MAT, suggesting occasional complementary regularization that is not uniform across models and metrics. Figure~\ref{fig:qual_deblur} shows REVD examples in which ReBlurED augmentation reconstructs sharper text edges and object boundaries with fewer residual artifacts than the displayed alternatives.

\noindent\textbf{Scaling with event-window variants.}
In the REVD in-domain setting with $\lvert\mathcal{D}^{tgt}\rvert=\lvert\mathcal{D}^{src}\rvert$, we synthesize one ($\times2$) or two ($\times3$) blurry observations per source sharp image, using a different event window for the second. The real-blur reference uses the original blurry observations of $\mathcal{D}^{src}$, i.e., the full real-data training set in Table~\ref{tab:main_result}, and is available only at $\times2$ because each source sharp image has one real blurry observation. Table~\ref{tab:scale} reports the EFNet results, where target-only training ($\times1$) yields $30.45$ dB. ReBlurED improves from $31.17$ to $31.32$ dB as the training set grows, whereas RSBlur degrades and ID-Blau improves only slightly. At $\times3$, ReBlurED exceeds the $\times2$ real-blur reference by $0.15$ dB. Details are provided in the supplementary material.

\subsection{Cross-Domain Reblurring}
\label{sec:exp_source}
We also consider a practical setting where the source and target datasets differ in blur and event distributions, and assess whether ReBlurED-synthesized blur provides better supervision than directly pooling source data.

\noindent
\textbf{Setup.}
This scenario uses a different dataset for $\mathcal{D}^{src}$ and $\mathcal{D}^{tgt}$.
We treat REVD~\cite{kim2024frequency} or EventAid~\cite{duan2023eventaid} as $\mathcal{D}^{tgt}$ and use its full real training triplets to learn $G$.
We then apply the target-trained generator $G$ to sharp-event pairs from a different source dataset and replace only their blurry observations to form $\tilde{\mathcal{D}}^{src}$.
The source sharp targets and event streams remain unchanged.
We use the other primary dataset and EVRB~\cite{kim2024cmta} as sources, producing four source-target settings.
For direct real-source pooling, we instead retain the original source blurry observations.
The two variants differ only in their blurry observations and both retain the source event-distribution mismatch described in the introduction.

\noindent
\textbf{Results.}
Table~\ref{tab:cross_domain} reports cross-domain reblurring results. ID-Blau underperforms target-only training in all settings, while the evaluated RSBlur implementation yields mixed results. ReBlurED consistently outperforms both target-only training and direct real-source pooling in PSNR and SSIM. Compared with real-source pooling, the improvements range from $0.17$ to $0.59$ dB in PSNR and from $0.0010$ to $0.0065$ in SSIM. Since the source sharp targets, events, and event-distribution shift remain fixed, these results support cross-domain blurry-observation replacement and indicate that real source blur is not necessarily the most compatible supervision for the target task. The gains, however, may also reflect changes in regularization, sample difficulty, and other blur statistics.

\section{Conclusion}
\label{sec:conclusion}
We presented ReBlurED for scaling event-based deblurring supervision beyond limited real-world datasets. ReBlurED transforms external sharp images and event streams into target-compatible blurry observations without requiring source blur or per-source retraining. Its BKG module introduces event-conditioned spatial guidance, while event-window variation generates multiple blur variants from each sharp image for scalable data expansion. Experiments demonstrate that ReBlurED achieves the best evaluated synthesis quality and consistently improves performance across diverse deblurring backbones in both in-domain and cross-domain settings. These results establish ReBlurED as an effective approach for scaling event-based deblurring supervision using heterogeneous external data.

{
\small
\bibliography{aaai2027}
}

\clearpage
\twocolumn[\begin{center}{\Large\bf Supplementary Material}\end{center}\vspace{1em}]

\setcounter{section}{0}
\setcounter{figure}{0}
\setcounter{table}{0}
\setcounter{equation}{0}
\renewcommand{\thefigure}{A\arabic{figure}}
\renewcommand{\thetable}{A\arabic{table}}
\renewcommand{\theequation}{S\arabic{equation}}
\renewcommand\thesection{\Alph{section}}

\section{Limitations and Future Work}
\label{subsec:limit}
ReBlurED amortizes reblurring over additional sharp-event pairs, but it still requires real target blur-sharp-event triplets to learn the target-domain conditional blur distribution and thus cannot be calibrated to targets without paired events.
Its cross-domain application retains source appearance and event-distribution shifts while replacing only the source blurry observations.
Performance may therefore depend on how far an external sharp-event condition lies from the support observed during target training.
Our cross-dataset evaluation is performed in four source-target settings and does not establish the same outcome for arbitrary datasets, cameras, or deblurring backbones.
The FID, KID, LPIPS, downstream metrics, and qualitative comparisons support target-domain alignment and training utility, but they neither verify an exact physical trajectory nor isolate a single capture factor responsible for the gains.
Although ReBlurED scales supervision without real source blurry observations or per-source generator retraining, its 50-step diffusion sampler still incurs generation cost.
Future work may investigate adaptation to targets without paired events, faster sampling, video-level temporal coherence, robustness to extreme event noise, explicit synthetic-to-real distribution analysis, and joint training with downstream deblurring networks.

\section{Architecture Details}
\label{subsec:arch}
\noindent\textbf{Diffusion backbone.}
We use a lightweight UNet-based diffusion backbone. The network operates on $128\times128$ feature maps and takes a 16-channel input (3 for noise, 3 for sharp image, 10 for events), predicting a 3-channel output. The architecture consists of three resolution levels in both the encoder and decoder, with channel widths set to $[64, 128, 192]$ for the successive scales. At each resolution level, we stack two residual convolutional blocks. All residual blocks use GroupNorm with 32 groups and SiLU activations, and spatial resolution is changed by strided convolution-based downsampling or upsampling. The bottleneck operates at the highest width of 192 channels, and we enable self-attention at this stage with 8 attention heads.

Consistent with the main paper, $\ell$ denotes spatial scale rather than the sequential order of individual blocks. The encoder and bottleneck features are indexed by scale, with the last scale $\ell=L$ corresponding to the bottleneck. When multiple residual blocks share the same spatial resolution, an internal block index $k$ matches their residuals to the corresponding backbone blocks in execution order. We suppress $k$ in the following equations for clarity.

\noindent\textbf{BKG module.}
Architecturally, the Blur Kernel Guidance (BKG) branch is implemented as a lightweight UNet-style encoder-bottleneck network that mirrors the down path of the frozen diffusion UNet.
At each diffusion step, the BKG branch takes as input the same concatenated tensor as the backbone,
$\hat{{x}}_t = [\mathbf{x}_t, c_{\text{sharp}}, c_{\text{event}}] \in \mathbb{R}^{16 \times 128 \times 128}$, 
and processes it using time-conditioned residual blocks with channel widths $[64, 128, 192]$ across three resolution levels.
From the encoder feature $F^{\ell}$ at scale \(\ell\), a Local Kernel Aggregation (LKA) head predicts spatially varying convolution kernels \(K^{\ell}\). These kernels are applied to the resolution-matched unfolded feature tensor to produce an intermediate residual feature map $r^{\ell}$. By construction, each $r^{\ell}$ matches the spatial resolution and channel dimension of the corresponding backbone feature.

To implement Event-conditioned Blur Gating (EBG), we attach a lightweight event-only blur encoder to the BKG branch. This encoder takes only the event channels \(c_{\text{event}}\) (10 channels in our implementation) and applies a \(3{\times}3\) stem convolution with SiLU activation, followed by several residual blocks without downsampling and a final \(3{\times}3\) convolutional head. A Softplus activation then produces a non-negative single-channel weight of size \(1{\times}128{\times}128\). This weight is bilinearly resized to each spatial scale \(\ell\), yielding \(\mathbf{w}^{\ell}_{\text{gate}}\), and modulates the LKA residuals via
\begin{equation}
r^{\ell}_{\text{gated}} = r^{\ell} \odot \bigl(1 + \alpha_{\ell} \mathbf{w}^{\ell}_{\text{gate}}\bigr),
\end{equation}
where \(\alpha_{\ell}\) are learnable scalars initialized to a small value so that the injected guidance starts close to identity.
Finally, the collection of these gated residuals $\{r^{\ell}_{\text{gated}}\}$ is passed to the UNet as additional residuals for the down blocks and the mid block.

\begin{figure*}[t]
    \centering
    \includegraphics[width=.99\linewidth]{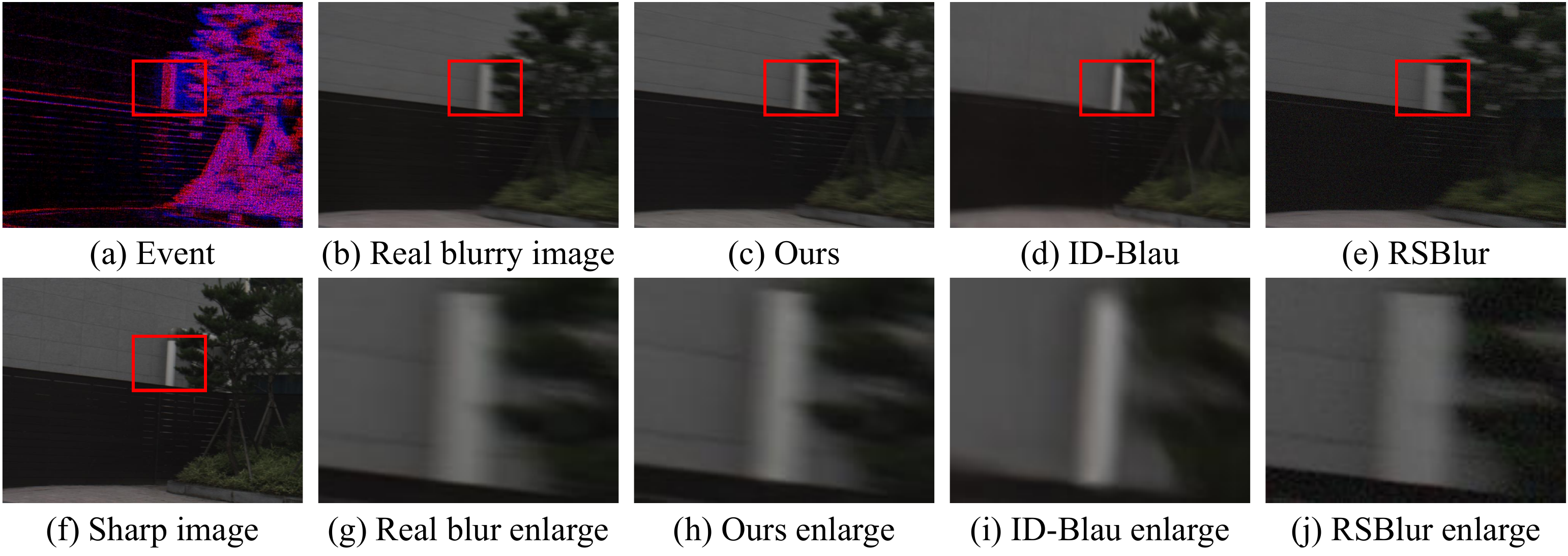}
    \caption{\textbf{Qualitative comparison of blur synthesis results} on REVD~\cite{kim2024frequency}. (a) Input events and (b) corresponding real blurry images. Blur synthesized by (c) ReBlurED, (d) ID-Blau~\cite{wu2024id}, and (e) RSBlur~\cite{rim2022realistic}. (f) Input sharp image. (g-j) Zoomed-in views of the red boxes in (b-e).}
    \label{fig:supp_qual_blur_revd}
\end{figure*}

\begin{figure*}[t!]
    \centering
    \includegraphics[width=.99\linewidth]{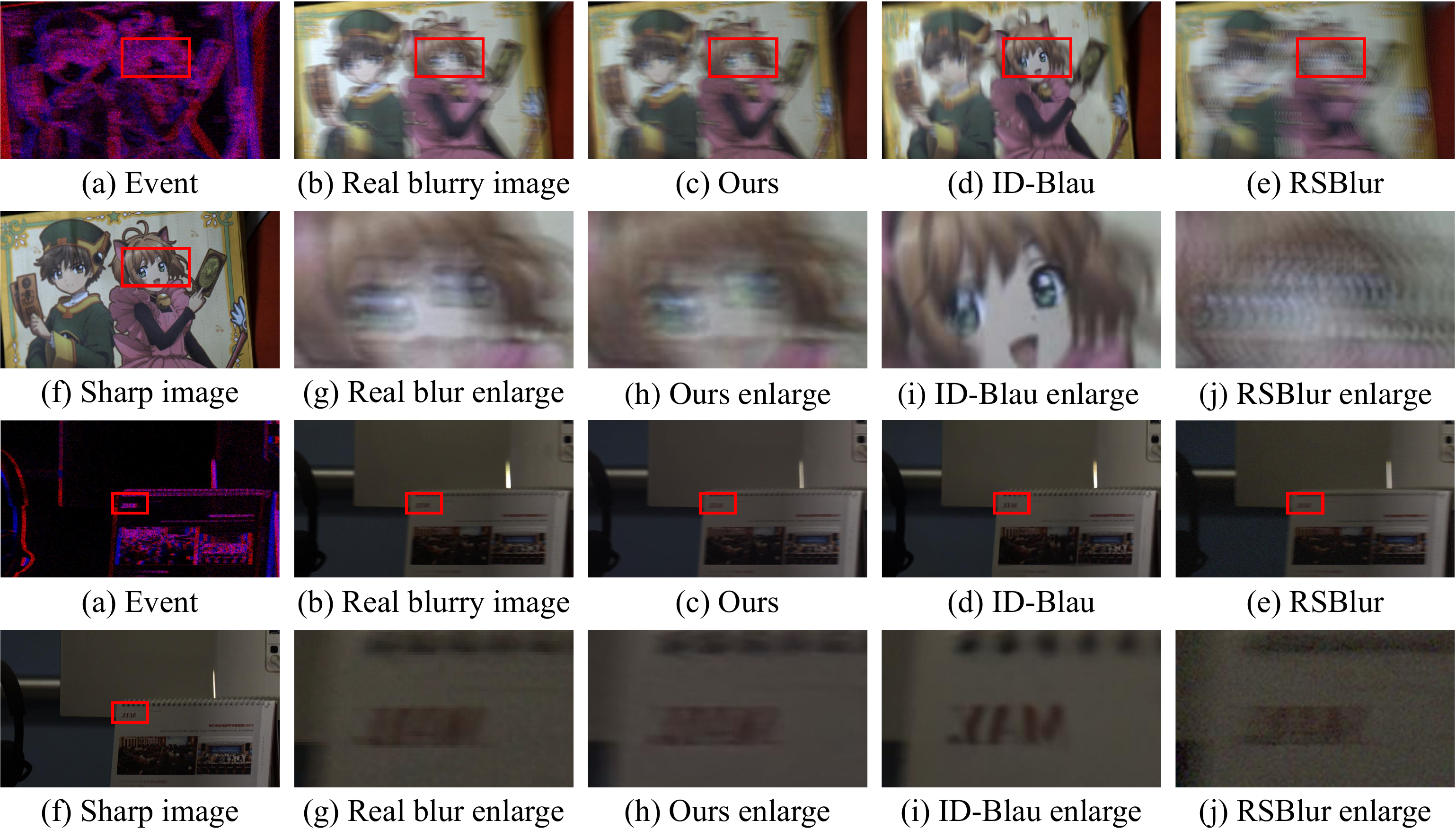}
    \caption{\textbf{Qualitative comparison of blur synthesis results} on EventAid~\cite{duan2023eventaid}. (a) Input events and (b) corresponding real blurry images. Blur synthesized by (c) ReBlurED, (d) ID-Blau~\cite{wu2024id}, and (e) RSBlur~\cite{rim2022realistic}. (f) Input sharp image. (g-j) Zoomed-in views of the red boxes in (b-e).}
    \label{fig:supp_qual_blur_aid}
\end{figure*}

\section{Additional Results}
\label{sec:deferred}

This section presents results referenced in the main paper but deferred to the supplementary material due to space constraints.
These results include qualitative blur synthesis comparisons on REVD~\cite{kim2024frequency} and EventAid~\cite{duan2023eventaid}, qualitative deblurring comparisons on REVD, visual ablations of the BKG components, and qualitative blur variation through event-window duration.

\begin{figure*}[t]
    \centering
    \includegraphics[width=.8\linewidth]{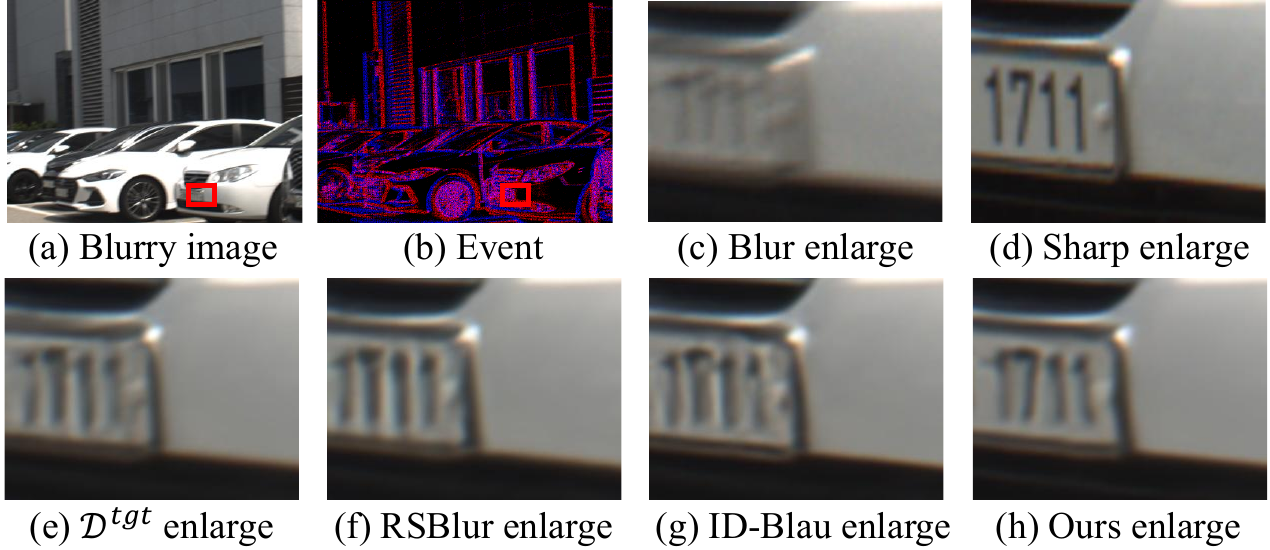}
    \caption{\textbf{Qualitative comparison of deblurring performance on the REVD~\cite{kim2024frequency} dataset.} (a) Input blurry frame and (b) its corresponding event stream. (c) Zoomed-in view of the red box in (a). (d) Ground-truth sharp frame. (e-h) Deblurred results from models trained with (e) only $\mathcal{D}^{tgt}$, or additionally with blurry observations synthesized by (f) RSBlur~\cite{rim2022realistic}, (g) ID-Blau~\cite{wu2024id}, and (h) Ours.}
    \label{fig:supp_qual_deblur}
\end{figure*}

\noindent\textbf{Additional Qualitative Blur Synthesis Results on REVD and EventAid.}
Figures~\ref{fig:supp_qual_blur_revd} and \ref{fig:supp_qual_blur_aid} provide additional qualitative comparisons on REVD and EventAid.
In the displayed examples, ID-Blau~\cite{wu2024id} retains sharp regions or produces spatially uneven blur on some textureless and animated content where RGB-derived motion estimation is challenging.
The evaluated RSBlur~\cite{rim2022realistic} implementation shows fragmented or discrete patterns in several fast-motion regions.
ReBlurED produces smoother, spatially varying blur whose visible extent follows the corresponding event-active regions and more closely resembles the paired target-domain blurry observations.
This behavior is consistent with direct event conditioning and target-domain training, although these examples do not verify an exact event-derived motion trajectory.

\noindent\textbf{Qualitative Deblurring Comparison on REVD.}
\Cref{fig:supp_qual_deblur} compares deblurring models trained with different blurry-observation construction strategies in the controlled in-domain setting.
In the displayed examples, EFNet trained with ReBlurED-generated observations recovers sharper text edges and object boundaries than the target-only, ID-Blau, and RSBlur alternatives.
The ID-Blau and RSBlur results contain more visible artifacts or residual blur in these regions, whereas ReBlurED-trained outputs more closely follow the ground-truth local structures.
Together with the quantitative gains in the main paper, these examples demonstrate the downstream utility of the blurry observations generated by the target-trained model.
The figure alone does not isolate motion inconsistency as the cause of the differences.

\begin{figure}[t]
    \centering
    \includegraphics[width=0.99\linewidth]{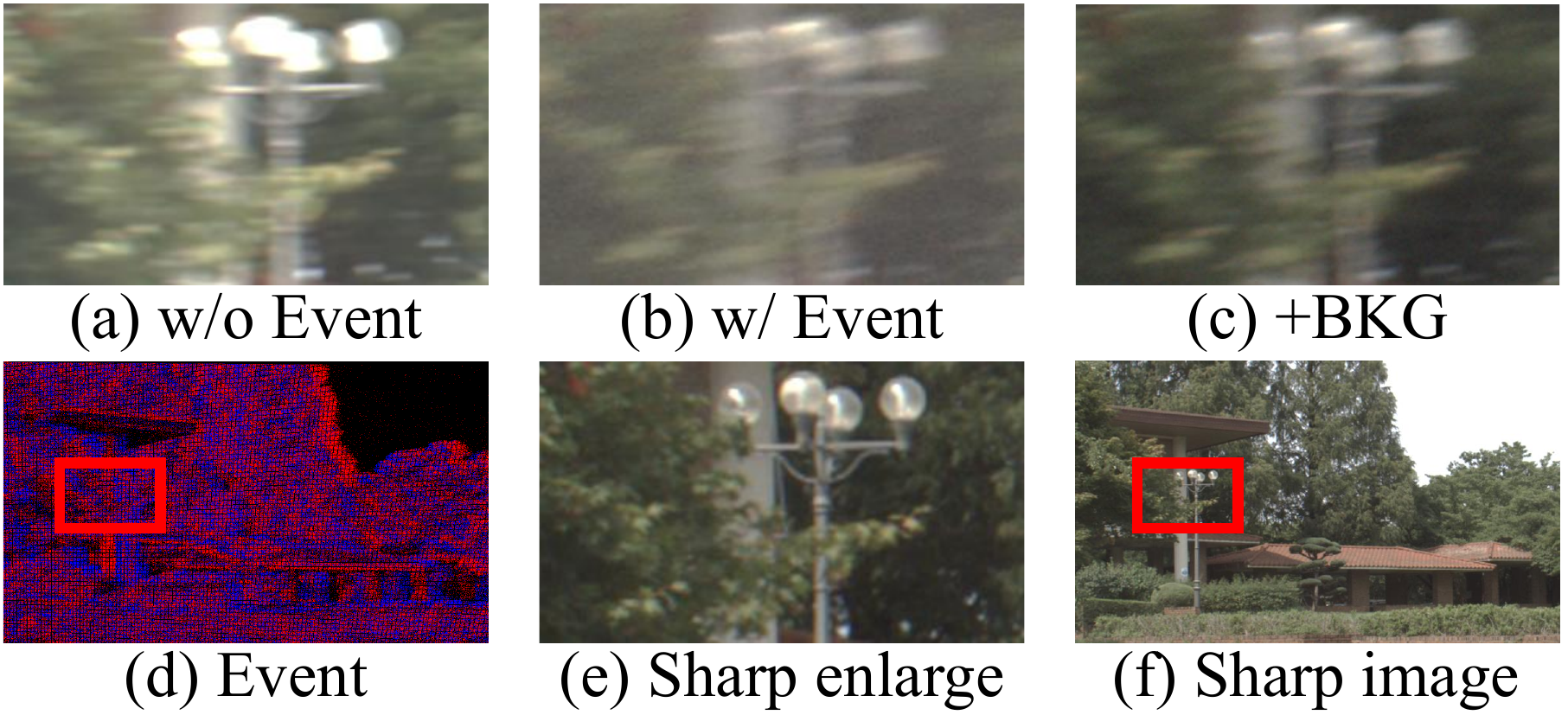}
    \caption{\textbf{Visual ablations of BKG components.} Panel (a) omits event conditioning, panel (b) uses event concatenation, and panel (c) uses the full BKG. These panels correspond to rows (a), (b), and (d) of the main-paper ablation table. The event-plus-LKA variant in table row (c) is omitted because its visual difference from the full model is subtle at this scale.}
    \label{fig:supp_ablation}
\end{figure}

\noindent\textbf{Visual Ablation of the BKG Components.}
\Cref{fig:supp_ablation} compares three configurations reported in the main-paper ablation table.
Panel (a), corresponding to row (a) of the table, produces a generic output without event conditioning.
Event concatenation in panel (b) introduces an event-dependent spatial pattern.
The full BKG in panel (c), corresponding to row (d), further refines the local aggregation pattern and its spatially varying strength.
Together with the $2.59$ dB improvement from row (a) to row (d), these examples support the contribution of the combined event-conditioned architecture without assigning a physical direction or magnitude to the learned kernels or weights.

\begin{figure*}[t]
    \centering
    \includegraphics[width=.99\linewidth]{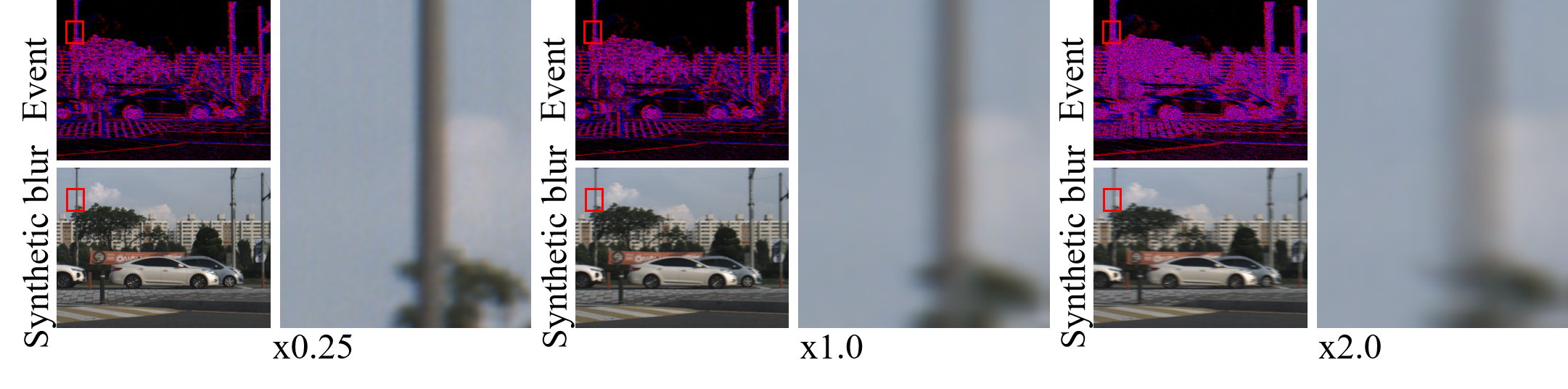}
    \caption{\textbf{Blur variation through event-window duration.} Using the same sharp image with event streams of different lengths ($\times0.25$, $\times1.0$, and $\times2.0$), the displayed output varies from less to more elongated blur as the window grows.}
    \label{fig:supp_control}
\end{figure*}

\noindent\textbf{Blur Variation via Event-Window Duration.}
\Cref{fig:supp_control} applies event streams with temporal lengths of $\times0.25$, $\times1.0$, and $\times2.0$ relative to the original event window paired with the same sharp image.
For every duration, the selected events are converted to the same 10-bin voxel-grid representation used during training.
In these examples, longer windows produce more elongated blur, whereas shorter windows produce less blur, providing a consistent axis of variation in visible blur extent.
The generator can therefore produce multiple blur variants from the same sharp input without retraining.
We use these variants for the data-scaling experiment in the following section, reported in Table~4 of the main paper.
This experiment demonstrates empirical blur variation through event-window duration rather than calibrated estimation of physical motion strength.

\section{Scaling with Event-Window Variants}
\label{sec:blur_factor}

As described in the main paper, a trained ReBlurED generator can process additional sharp-event pairs without using real source blurry observations or per-source retraining.
Here, we evaluate this scaling property in the controlled in-domain REVD setting used in the main paper rather than in the cross-domain setting.
The training split is divided into equal-sized, disjoint subsets, such that $\lvert\mathcal{D}^{tgt}\rvert=\lvert\mathcal{D}^{src}\rvert$.
Varying the event-window duration produces multiple blurry observations from each source sharp input using the same target-trained generator.
Each event-window variant is converted to the same 10-bin voxel-grid representation used during training.
Together, these properties support scalable expansion of deblurring supervision.
We evaluate this capability by increasing the relative training-set size to $\times2$ and $\times3$.
For comparison, ID-Blau~\cite{wu2024id} and RSBlur~\cite{rim2022realistic} generate additional variants through their respective flow and interpolation mechanisms.
This experiment measures the downstream effect of increasing the synthesized training set rather than the accuracy of calibrated physical blur strength.

Table~4 of the main paper reports EFNet performance on REVD for different blur-construction methods and relative training-set sizes. The setting follows the controlled in-domain experiment in the main paper, with additional variants used only to increase the number of synthesized blurry observations. A relative size of $\times1$ denotes training with only $\mathcal{D}^{tgt}$. Because $\mathcal{D}^{tgt}$ and $\mathcal{D}^{src}$ have the same number of samples, the $\times2$ setting adds one synthesized blurry observation per source sharp image, while $\times3$ adds two observations generated with different event-window durations. For comparison, RSBlur changes the number of interpolated frames used for blur synthesis~\cite{rim2022realistic}, whereas ID-Blau varies optical flow~\cite{wu2024id}.

These results show that event-window variants provide useful additional supervision within the evaluated scaling range, without implying an unlimited monotonic trend or greater physical fidelity than real blur.

\section{Additional Blur Synthesis Baselines}
\label{sec:more_baselines}

We additionally compare ReBlurED with two recent event-guided blur synthesis methods, EMP~\cite{cho2026event} and EvBS~\cite{jung2026evbs}, in the controlled in-domain REVD setting of the main paper.
Each method is trained or adapted on $\mathcal{D}^{tgt}$ to synthesize the blurry observations of $\mathcal{D}^{src}$.
EMP is fine-tuned on $\mathcal{D}^{tgt}$ for 2,000 steps, and EvBS uses the official code with its intrinsic synthesis and a configuration selected on $\mathcal{D}^{tgt}$.
EFNet~\cite{sun2022event} is then trained on $\mathcal{D}^{tgt} \cup \tilde{\mathcal{D}}^{src}$ with the configuration used for the RSBlur and ID-Blau baselines.
\Cref{tab:more_baselines} reports the synthesis metrics of the main paper together with the downstream EFNet results.
ReBlurED achieves the best FID, KID, LPIPS, PSNR, and SSIM.
EMP yields a higher FID than the sharp images and falls below target-only training, while EvBS improves over target-only training but remains below ReBlurED.

\begin{table}[t!]
\centering
\caption{\textbf{Comparison with additional blur synthesis baselines on REVD.} Synthesis quality is measured against the withheld real blurry observations of $\mathcal{D}^{src}$, and deblurring performance is measured with EFNet on the target-domain test set. KID is reported in $\times10^{-3}$.}
\setlength{\tabcolsep}{1.1mm}
\begin{tabular}{l|ccc|cc}
\hline
Blur for $\tilde{\mathcal{D}}^{src}$ & FID $\downarrow$ & KID $\downarrow$ & LPIPS $\downarrow$ & PSNR $\uparrow$ & SSIM $\uparrow$ \\
\hline
Target only & -- & -- & -- & 30.45 & 0.9054 \\
\hline
RSBlur & 29.84 & 10.78 & 0.0906 & 30.95 & 0.9116 \\
ID-Blau & 16.44 & 4.54 & 0.1074 & 30.84 & 0.9098 \\
EMP & 54.51 & 15.70 & 0.2474 & 30.16 & 0.8988 \\
EvBS & 32.52 & 11.45 & 0.1299 & 30.63 & 0.9048 \\
\textbf{Ours} & \textbf{16.04} & \textbf{2.51} & \textbf{0.0850} & \textbf{31.17} & \textbf{0.9151} \\
\hline
\end{tabular}
\label{tab:more_baselines}
\end{table}

\section{Perceptual Evaluation}
\label{sec:perceptual}

\noindent\textbf{No-Reference Image Quality.}
We evaluate DeQA-Score~\cite{you2025teaching} on the blurry observations of REVD $\mathcal{D}^{src}$.
To avoid resampling, each image is evaluated on its central $448\times448$ crop at native resolution, using the 1,773 frames available for all compared sets.
\Cref{tab:deqa} reports the mean score of each set and its difference from the real blurry observations.
ReBlurED shows the smallest difference from real blur.
Because DeQA-Score reflects the overall degradation level, it does not by itself establish blur realism.

\begin{table}[t!]
\centering
\caption{\textbf{DeQA-Score on REVD $\mathcal{D}^{src}$.} Mean score of each set and its difference from the real blurry observations.}
\begin{tabular}{l|cc}
\hline
Set & Mean & Difference from real \\
\hline
Sharp & 2.131 & +0.497 \\
Real blur & 1.634 & -- \\
\textbf{Ours} & 1.585 & \textbf{$-$0.049} \\
ID-Blau & 1.733 & +0.099 \\
RSBlur & 1.405 & $-$0.229 \\
EvBS & 1.769 & +0.135 \\
\hline
\end{tabular}
\label{tab:deqa}
\end{table}

\noindent\textbf{Human Study.}
We conduct a human study with 18 participants comparing ID-Blau, RSBlur, and ReBlurED.
Each participant ranks three REVD $\mathcal{D}^{src}$ samples, each shown as a $384\times384$ crop at native resolution.
The samples are taken from frames and regions with strong real motion blur so that differences among the synthesis methods are visible.
Each sample shows the full frame with the crop region, the sharp image, and the real blurry observation as references, followed by the three synthesized results labeled A, B, and C.
Method names are hidden, and the assignment of methods to A, B, and C is balanced across samples.
Participants rank the three results from 1 to 3 by jointly considering blur realism relative to the real blur, content preservation relative to the sharp image, and visible artifacts such as ghosting, color shifts, and unnatural noise.
ReBlurED is ranked first in 74\% of all rankings.

\section{Comparison with ControlNet-Style Injection}
\label{sec:more_downstream}

To examine whether the gain of BKG comes from its design rather than from an additional trainable branch, we replace BKG in Stage 2 with a ControlNet-style branch~\cite{zhang2023adding}.
The branch is a trainable copy of the encoder and middle blocks of the frozen Stage 1 UNet and takes the same input $\hat{x}_t$.
Its features are injected into the corresponding skip connections and the middle block through zero-initialized $1\times1$ convolutions, and it is trained with the same Stage 2 schedule as BKG.
EFNet is then trained on the resulting $\tilde{\mathcal{D}}^{src}$ in the same in-domain REVD setting.
As shown in \Cref{tab:controlnet}, the ControlNet-style branch performs comparably to Stage 1 without BKG and below BKG.

\begin{table}[t!]
\centering
\caption{\textbf{Comparison with ControlNet-style injection.} EFNet deblurring performance on REVD with blurry observations synthesized by each Stage 2 variant.}
\begin{tabular}{l|cc}
\hline
Stage 2 variant & PSNR $\uparrow$ & SSIM $\uparrow$ \\
\hline
No Stage 2 (Stage 1 only) & 30.95 & 0.9133 \\
ControlNet-style injection & 30.93 & 0.9126 \\
\textbf{BKG (Ours)} & \textbf{31.17} & \textbf{0.9151} \\
\hline
\end{tabular}
\label{tab:controlnet}
\end{table}

\section{Analysis of the Diffusion Sampling Process}
\label{sec:diff}

\begin{figure*}[t!]
    \centering
    \includegraphics[width=0.96\linewidth]{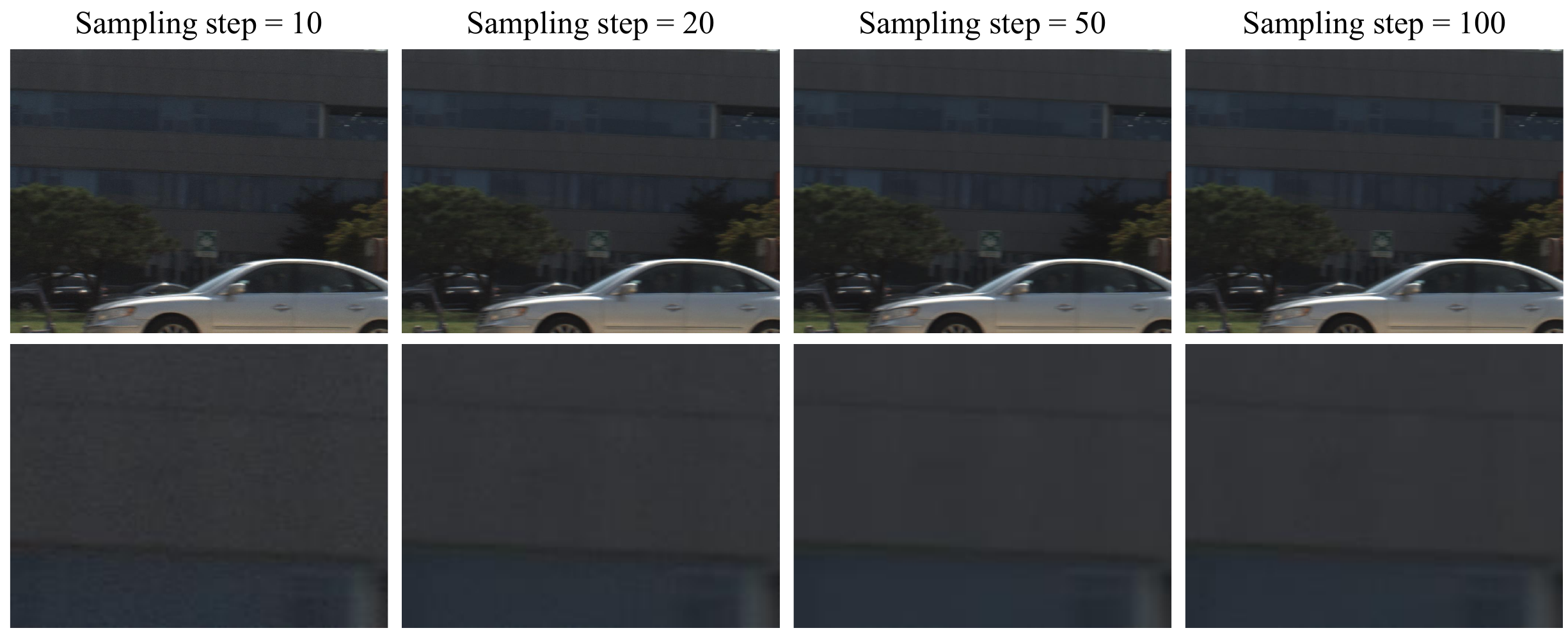}
    \caption{\textbf{Effect of diffusion sampling steps on synthesized blur.} Results generated with 10, 20, 50, and 100 sampling steps. Fewer steps leave noticeable residual noise and texture grain, whereas 50 and 100 steps produce visually similar blur quality.}
    \label{fig:eval_step}
\end{figure*}

\noindent\textbf{Effect of the Number of Sampling Steps.}
We investigate how the number of DDIM~\cite{song2021denoising} reverse sampling steps affects the synthesized blur. \Cref{fig:eval_step} shows qualitative results for 10, 20, 50, and 100 steps. With 10 or 20 steps, the images retain residual noise and fine-scale grain, especially in flat regions. Increasing the number of steps to 50 substantially reduces this noise and produces a stable blur appearance. The visual difference between 50 and 100 steps is marginal, while computational cost increases linearly with the number of steps.

We also study how the number of sampling steps used to synthesize training observations affects downstream deblurring. We train identical deblurring models on blurry-sharp pairs generated with either 10 or 50 steps and evaluate them on the same test set. As reported in Tab.~\ref{tab:sampling_steps}, the two settings yield nearly identical PSNR and SSIM, indicating that the restoration network is largely robust to this change in sampling steps. Together with Fig.~\ref{fig:eval_step}, these results show that 50 steps reduce residual noise in flat regions while balancing visual quality and sampling cost. We therefore use 50 sampling steps to synthesize training data.

\begin{table}[t!]
\centering
\caption{\textbf{Effect of diffusion sampling steps on deblurring performance.}
Quantitative comparison of deblurring models trained on synthesized blurry observations
generated with different numbers of sampling steps.}
\begin{tabular}{l|ll}
\hline
                 & PSNR & SSIM \\ \hline
10 sampling steps & 31.16     & 0.9139     \\
50 sampling steps (Ours) & 31.17     & 0.9151 \\ \hline
\end{tabular}
\label{tab:sampling_steps}
\end{table}

\begin{figure}[t!]
    \centering
    \includegraphics[width=0.99\linewidth]{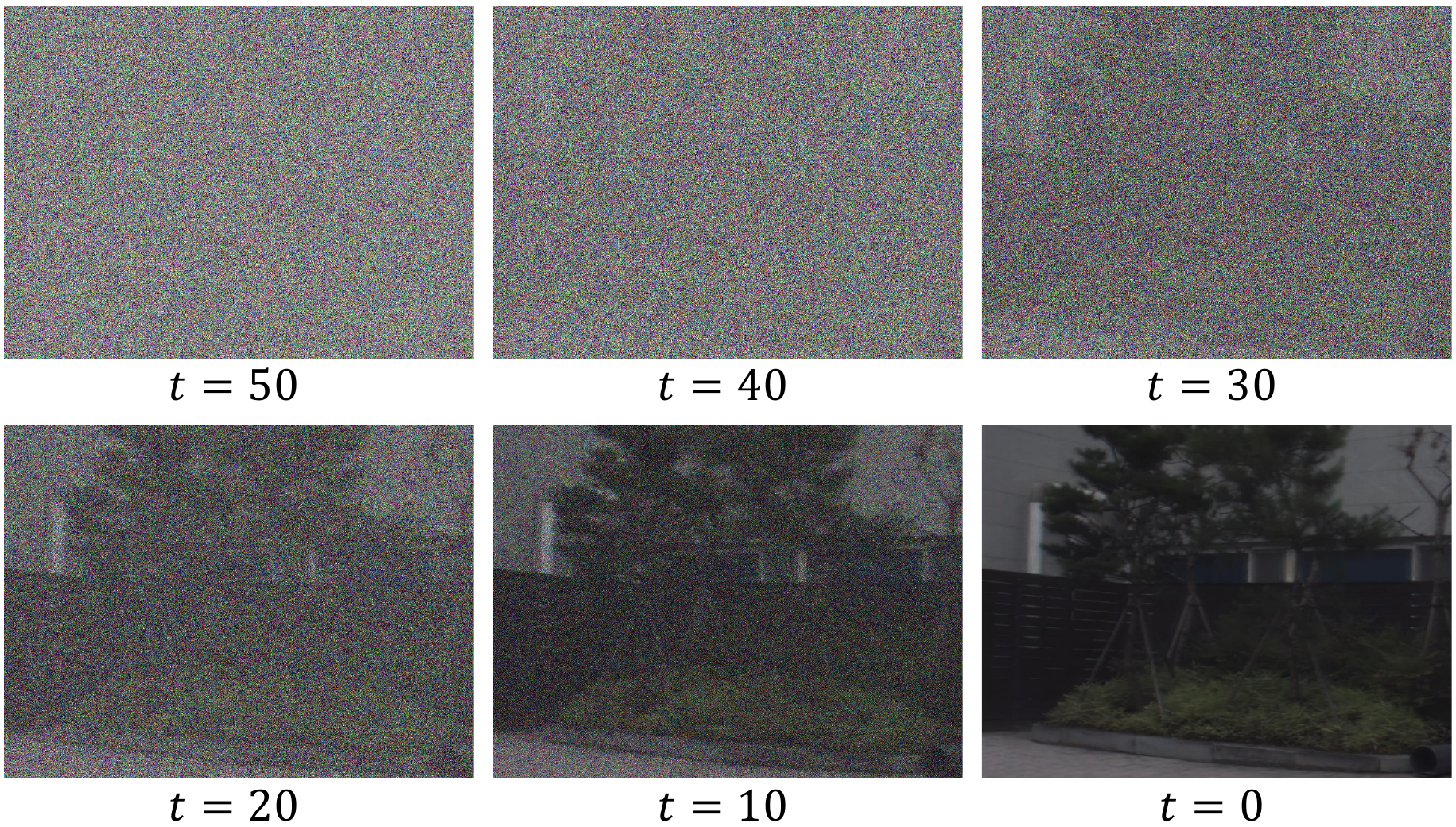}
    \caption{\textbf{Reverse denoising trajectory.}
    Visualization of intermediate samples $\mathbf{x}^{(s)}$ during the reverse
    diffusion process. As the sampling-step index $s$ decreases from $50$ to $0$, the model gradually
    removes Gaussian noise, first revealing the scene structure and blur
    pattern, and then refining contrast in the final
    steps while preserving the synthesized blur.}
    \label{fig:denoising}
\end{figure}

\noindent\textbf{Reverse Denoising Trajectory.}
To examine the event-guided blur synthesis process, we visualize intermediate samples $\mathbf{x}^{(s)}$ along the reverse denoising trajectory in Fig.~\ref{fig:denoising}. We run DDIM sampling with 50 reverse steps and show $\mathbf{x}^{(s)}$ at sampling-step indices $s\in\{50,40,30,20,10,0\}$. Here, $s$ denotes the number of remaining reverse updates and is distinct from the diffusion timestep $t$ used in the main-paper training objective. A larger $s$ therefore corresponds to an earlier, noisier sampling state, while $s=0$ denotes the final synthesized blurry image $\mathbf{x}^{(0)}$. At $s\ge 40$, Gaussian noise dominates and only global brightness is faintly visible. As $s$ decreases to $30$ and $20$, coarse scene structure and the overall blur pattern emerge while fine details remain noisy. During the final steps ($s\le 10$), the model primarily removes residual noise and refines edges and textures while preserving the previously formed event-conditioned blur pattern. This visualization suggests that coarse structure and blur extent emerge relatively early, followed by noise and texture refinement. It illustrates how the target-trained diffusion prior and conditioning jointly shape the output but does not measure event-to-trajectory consistency.

\section{Additional Qualitative Results}
\label{sec:suppl_qual}
\begin{figure*}[p]
    \centering
    \captionsetup{type=figure}
    \includegraphics[width=.99\linewidth]{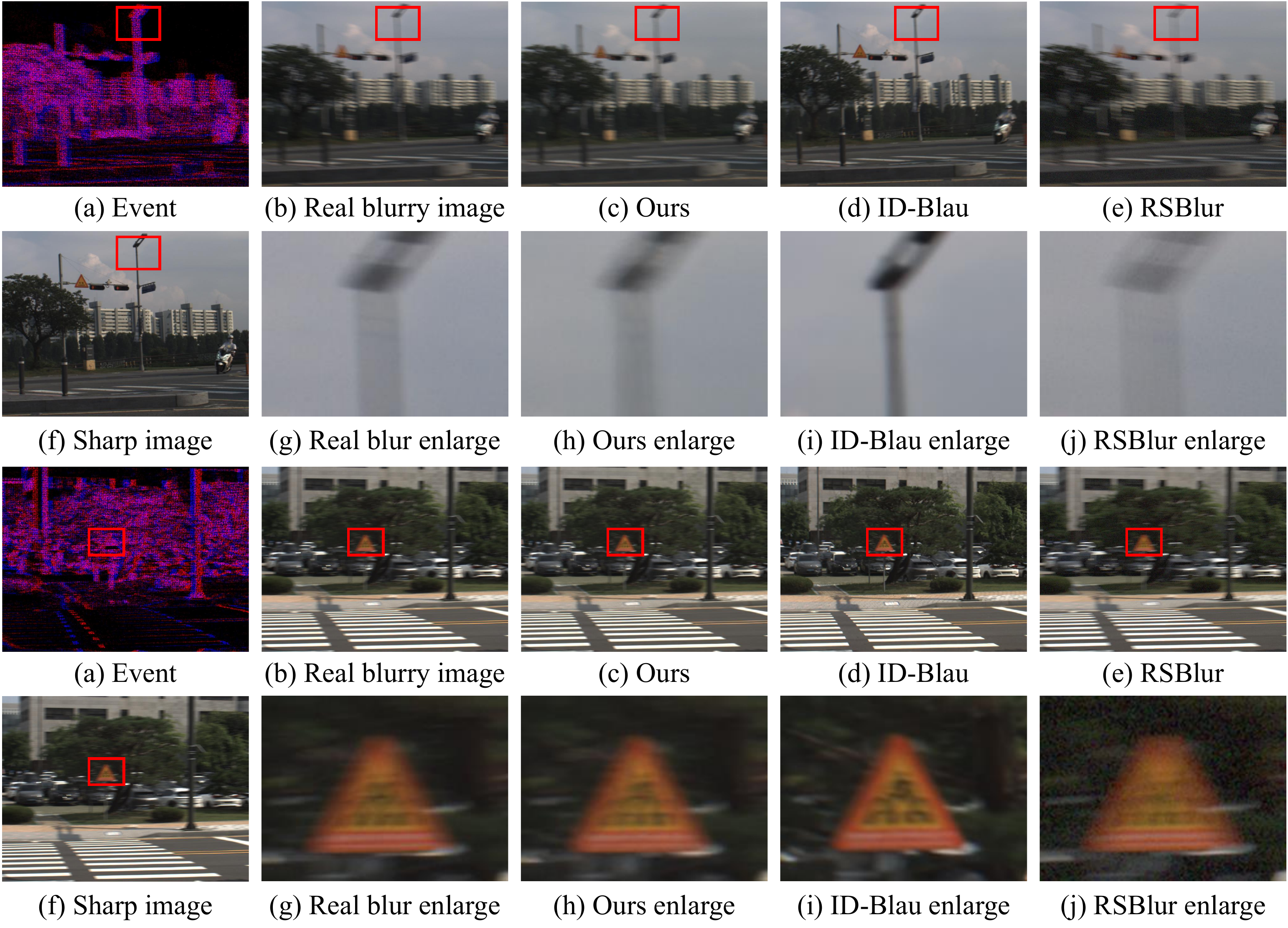}
    \caption{\textbf{Additional synthesized blurry observations on REVD~\cite{kim2024frequency}.}}
    \label{fig:more_qual_blur}
\end{figure*}

\begin{figure*}[p]
    \centering
    \captionsetup{type=figure}
    \includegraphics[width=.99\linewidth]{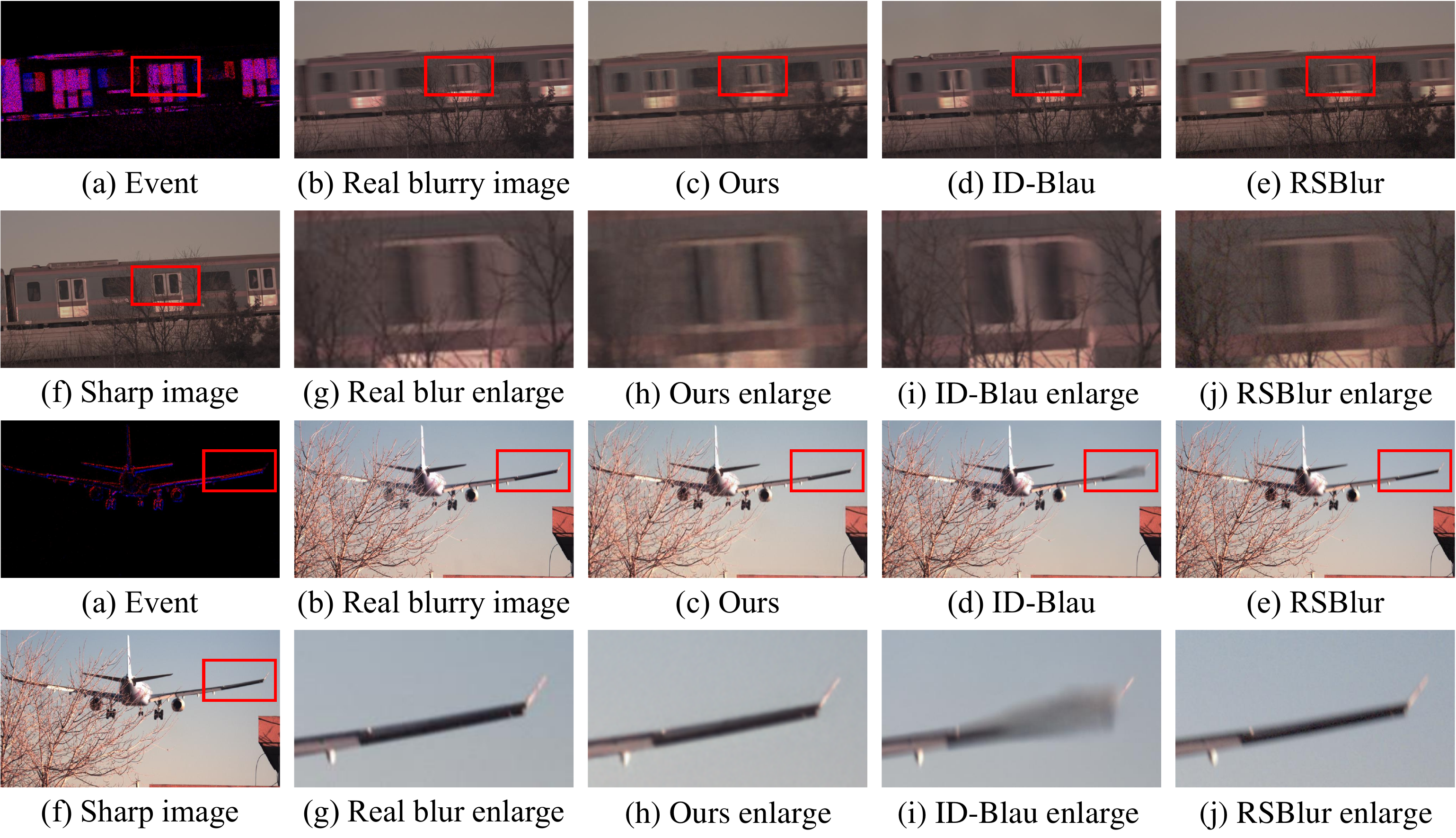}
    \caption{\textbf{Additional synthesized blurry observations on EventAid~\cite{duan2023eventaid}.}}
    \label{fig:more_qual_blur2}
\end{figure*}

We present additional synthesized blurry observations in Figs.~\ref{fig:more_qual_blur} and~\ref{fig:more_qual_blur2}.
The examples show visually plausible and spatially varying blur patterns across REVD and EventAid.
In the second-row signboard example, the generated observation reproduces the visible double-image pattern around the person's head on a largely planar structure.
Together with the distributional metrics in the main paper, these results show that ReBlurED generates diverse local blur patterns resembling target-domain observations, although they do not independently verify exact physical formation fidelity.

\begin{figure*}[p]
    \centering
    \captionsetup{type=figure}
    \includegraphics[width=.99\linewidth]{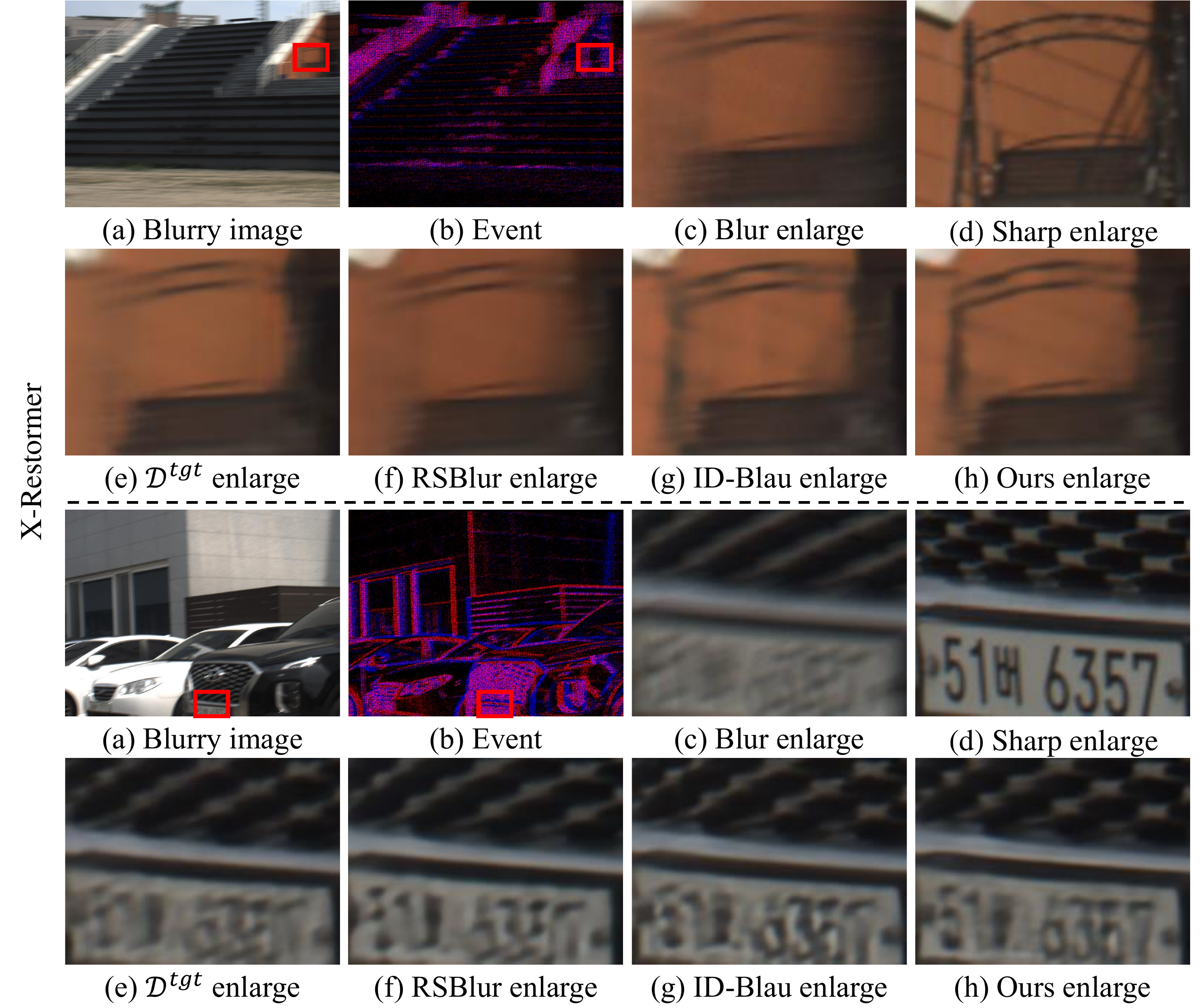}
    \caption{\textbf{Additional qualitative deblurring results using X-Restormer~\cite{chen2024comparative}.} $\mathcal{D}^{tgt}$ denotes training with only the target data, while the other models use additional blurry observations generated by the corresponding synthesis method.}
    \label{fig:more_qual}
\end{figure*}

\begin{figure*}[p]
    \centering
    \captionsetup{type=figure}
    \includegraphics[width=.99\linewidth]{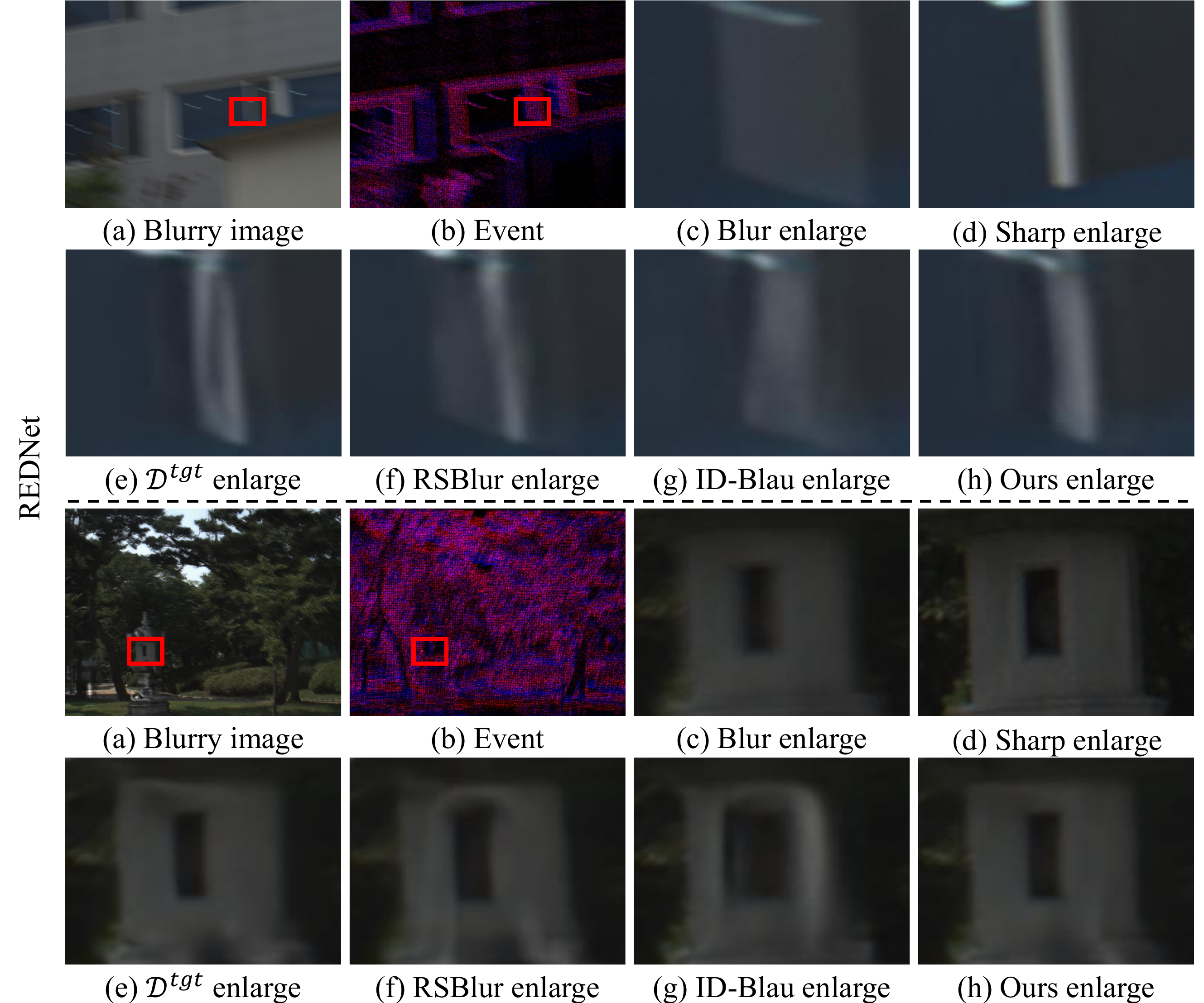}
    \caption{\textbf{Additional qualitative deblurring results using REDNet~\cite{xu2021motion}.} $\mathcal{D}^{tgt}$ denotes training with only the target data, while the other models use additional blurry observations generated by the corresponding synthesis method.}
    \label{fig:more_qual2}
\end{figure*}

\begin{figure*}[p]
    \centering
    \captionsetup{type=figure}
    \includegraphics[width=.99\linewidth]{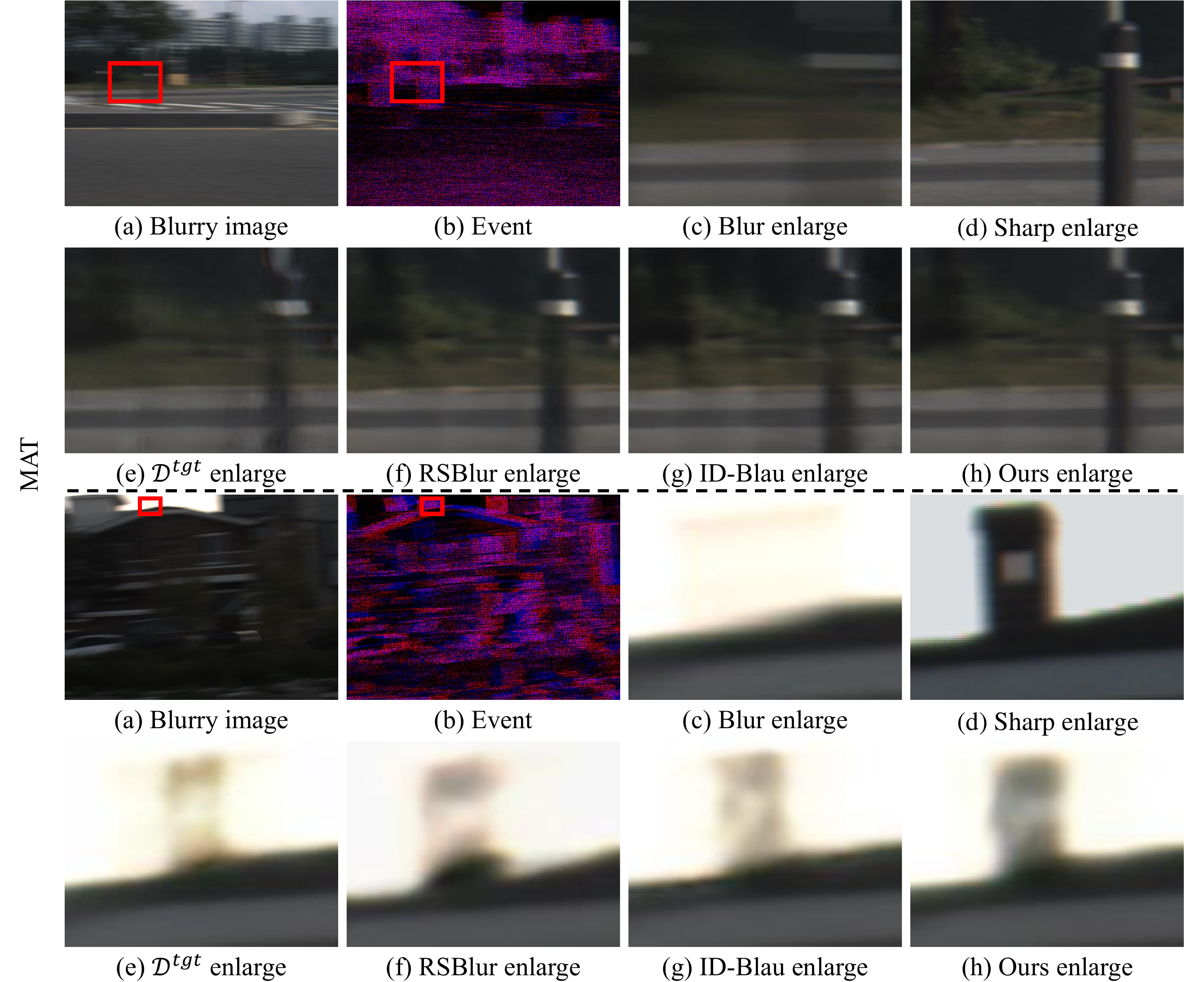}
    \caption{\textbf{Additional qualitative deblurring results using MAT~\cite{xu2025motion}.} $\mathcal{D}^{tgt}$ denotes training with only the target data, while the other models use additional blurry observations generated by the corresponding synthesis method.}
    \label{fig:more_qual3}
\end{figure*}

We also provide additional qualitative deblurring comparisons for X-Restormer~\cite{chen2024comparative}, REDNet~\cite{xu2021motion}, and MAT~\cite{xu2025motion} in Figs.~\ref{fig:more_qual},~\ref{fig:more_qual2}, and~\ref{fig:more_qual3}, respectively.
Across the displayed examples, models trained with ReBlurED-generated observations produce sharper reconstructions that more closely follow the ground-truth structures than the displayed alternatives.

\end{document}